\documentclass[lettersize,journal]{IEEEtran}
\usepackage{amsmath,amsfonts}
\usepackage{algorithmic}
\usepackage{algorithm}
\usepackage{array}
\usepackage[caption=false,font=normalsize,labelfont=sf,textfont=sf]{subfig}
\usepackage{textcomp}
\usepackage{stfloats}
\usepackage{url}
\usepackage{verbatim}
\usepackage{graphicx}
\usepackage{cite}
\usepackage{hyperref}
\usepackage{multirow}
\usepackage{booktabs}
\usepackage{xcolor}

\usepackage{graphicx}

\usepackage{cleveref}

\crefname{section}{Sec.}{Secs.}
\Crefname{section}{Section}{Sections}
\Crefname{table}{Table}{Tables}
\crefname{table}{Tab.}{Tabs.}
\Crefname{figure}{Figure}{Figures}
\crefname{figure}{Fig.}{Figs.}

\newcommand{\condensedpara}[1]{\vspace{0.25em}\noindent\textbf{#1}}

\begin{document}

\title{360FST: Fusing Spherical and Style LoRAs for Stylized 360-Degree Panoramic Image Generation}

\author{Hai Wang, Mingzhi Dong, Stanislav Frolov, Xiaochen Yang, and Jing-Hao Xue
\thanks{Hai Wang and Jing-Hao Xue are with the Department of Statistical Science, University College London, London WC1E 6BT, U.K. (e-mail: haiwang001@hotmail.com).}
\thanks{Mingzhi Dong is with the Department of Computer Science, University of Bath, Bath BA2 7AY, UK.}
\thanks{Stanislav Frolov is with the German Research Center for Artificial Intelligence (DFKI), Kaiserslautern 67663, Germany.}
\thanks{Xiaochen Yang is with the School of Mathematics and Statistics, University of
Glasgow, Glasgow G12 8QQ, UK.}

\thanks{Corresponding author: Hai Wang}
}


% % column for its text to clear the IEEEpubid mark.

\maketitle

\begin{abstract}
    LoRA facilitates efficient customization of large text-to-image diffusion models and has inspired extensive research on composing multiple LoRA modules for content-style fusion in the perspective image domain. However, when these composition methods are applied to fusing a style LoRA with a spherical LoRA, which enforces global geometric structure required for 360-degree panoramic image synthesis, they often fail to faithfully transfer the target style due to the mismatch between perspective-trained style representations and the geometry-constrained panoramic generation domain. To address this, we propose \emph{360FST}, a simple yet effective spherical-style LoRA composition method leveraging prompt rearrangement and feature injection via a dual-branch diffusion architecture. By injecting style-relevant features into a geometry-enforcing spherical branch, \emph{360FST} enables high-fidelity stylized 360-degree panoramic image generation. Experiments show that \emph{360FST} outperforms existing LoRA composition strategies in balancing geometric fidelity and stylistic expressiveness. Code is available at \href{https://github.com/littlewhitesea/360FST}{https://github.com/littlewhitesea/360FST}.
\end{abstract}


\section{Introduction}
\label{sec:intro}

Low-Rank Adaptation (LoRA) \cite{lora} has emerged as an effective and widely adopted mechanism for parameter-efficient fine-tuning of large-scale pre-trained text-to-image models \cite{ldm,sdxl,flux}. By encoding task-specific knowledge into compact low-rank updates, LoRA enables rapid customization of powerful foundation models while largely preserving their generalization capabilities~\cite{lora_review,lora_dynamic,lora_peft_tip}. This flexibility has fostered a rich ecosystem of publicly available LoRA modules, spanning personalized content, artistic styles, and domain-specific attributes. 

Building on this success, recent studies have investigated the composition of multiple LoRA modules to integrate their effects within a single generative process~\cite{mix-of-show,lora-composer,ziplora,k-lora}. In particular, the fusion of content LoRAs (e.g., for specific characters or objects) with style LoRAs (e.g., for watercolor or oil painting) has been extensively explored~\cite{multi-lora,ziplora,b-lora,k-lora,qr-lora}. While these methods demonstrate good performance for content-style synthesis in the perspective image domain, their applicability to stylized 360-degree panoramic image generation remains unexplored.

\begin{figure}[t]
    \centering
\includegraphics[width=0.9\linewidth]{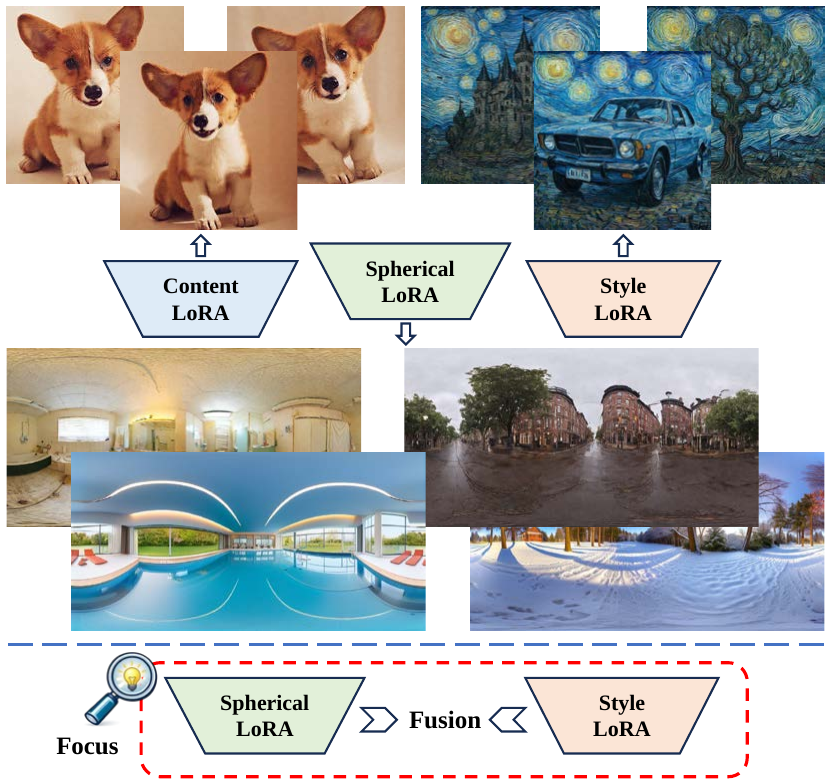}
    \caption{\textbf{Generated images using different types of individual LoRAs; and the focus of this study.} Note that we omit the text-to-image foundation model (e.g., SDXL~\cite{sdxl}) here, and that the content LoRA is included only for conceptual comparison.}
    \label{fig:teaser}
\end{figure}

\begin{figure*}[hbtp]
    \centering
\includegraphics[width=\linewidth]{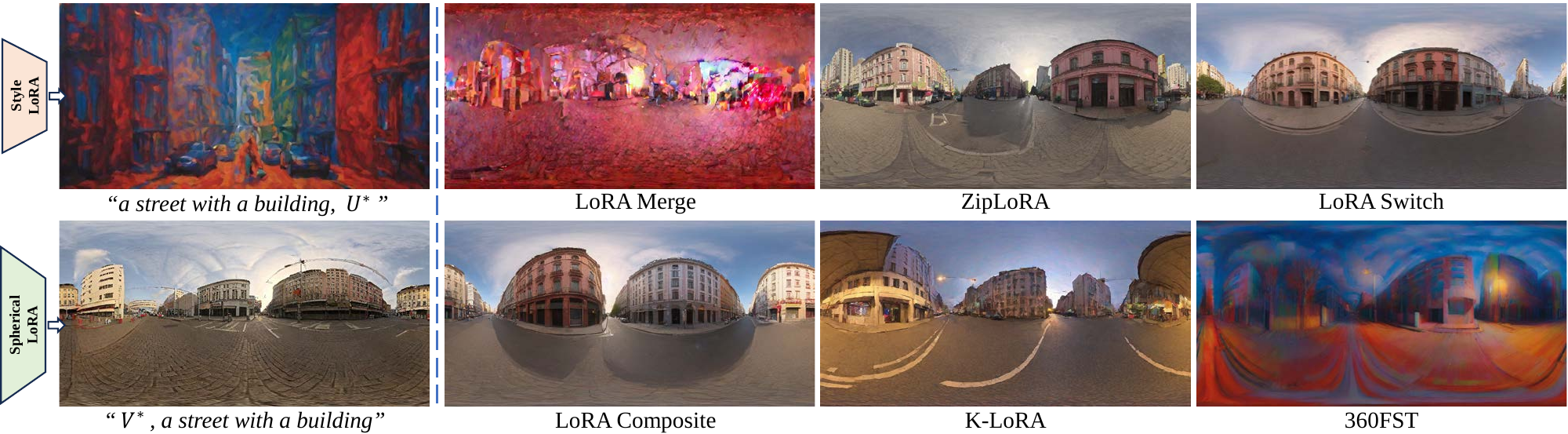}
    \caption{\textbf{Example of fusing a spherical LoRA and a style LoRA.} $V^{*}$ and $U^{*}$ denote the trigger words for the spherical and style LoRAs, respectively. For all LoRA composition methods, the input text prompt is \emph{``$V^{*}$, a street with a building, $U^{*}$''}. Our proposed \emph{360FST} can generate a 360-degree panoramic image reflecting the artistic attributes encoded by the style LoRA.}
    \label{fig:demo_comparison}
\end{figure*}

In this work, we explore a novel LoRA composition task departing from the conventional content-style paradigm: \textbf{the fusion of spherical LoRAs and style LoRAs} for stylized 360-degree panoramic image generation. As illustrated in~\cref{fig:teaser}, different types of LoRA encode distinct forms of information and serve unique functional roles in image generation. Content LoRAs capture the identity of subjects or objects, style LoRAs encode artistic appearance or texture, whereas spherical LoRAs are specifically designed to learn the global geometric structure required for 360-degree panoramic image synthesis~\cite{stitchdiffusion,diffpano,unipano}. Hence, successfully fusing spherical and style LoRAs is crucial and impactful, as it unlocks the vast potential of the public LoRA ecosystem for immersive content creation, enabling the generation of style-rich 360-degree panoramic environments.

A straightforward approach to this task is to apply existing content-style LoRA composition methods by substituting the content LoRA with a spherical LoRA. However, stylized 360-degree panoramic image synthesis requires transferring artistic attributes encoded by a style LoRA, typically trained on perspective images, into a geometry-constrained panoramic generation process, which introduces a pronounced mismatch between the two. Consequently, although these methods, originally designed for content-style fusion in the perspective image domain, largely preserve the global geometric structure imposed by the spherical LoRA, they often fail to effectively incorporate the aesthetic attributes encoded by the style LoRA, as shown in~\cref{fig:demo_comparison}. This limitation highlights the incompatibility between these LoRA composition strategies and the requirements of stylized 360-degree panoramic image synthesis.

 To address this issue, we propose a simple yet effective approach termed \emph{360FST}, built upon two core operations: \textbf{prompt rearrangement} and \textbf{feature injection}. Rather than directly processing a single mixed prompt, we decompose the input prompt into two rearranged prompts that drive a dual-branch architecture comprising a spherical branch and a style branch. During the generation process, we inject style-rich feature maps from the style branch into the spherical branch. This design enables \emph{360FST} to maintain the rigorous global geometric constraints necessary for 360-degree panoramic images, while simultaneously incorporating target stylistic attributes.

Our contributions are summarized as follows: (1) We make the first attempt to fuse spherical LoRAs and style LoRAs for generating stylized 360-degree panoramic images. (2) We propose \emph{360FST}, a dual-branch framework that leverages prompt rearrangement and feature injection to enable faithful style transfer while preserving 360-degree panoramic geometric structure. (3) Extensive experiments demonstrate that \emph{360FST} achieves a superior trade-off between geometric fidelity and style similarity compared with existing LoRA composition strategies.

\section{Related Work}
\label{sec:related_work}

\condensedpara{360-Degree Panoramic Image Generation.} Text-driven synthesis of 360-degree panoramic images~\cite{diffusion360,stitchdiffusion,panfusion,omni2,spotdiffusion,spherediff,par} has achieved substantial progress in terms of prompt fidelity and generation quality.  A comprehensive overview of these developments is provided in a recent survey~\cite{pano_gen_survey}. Within this domain, several representative approaches~\cite{stitchdiffusion,diffpano,layerpano3d,unipano} leverage LoRA modules~\cite{lora} to learn the global geometric structure inherent in 360-degree panoramic images, thereby empowering pre-trained text-to-image diffusion models~\cite{ldm,flux} to synthesize compliant 360-degree panoramic images. We denote these geometrically specialized modules as spherical LoRAs. In this work, we extend this paradigm to a new framework: fusing spherical LoRAs with style LoRAs for stylized 360-degree panoramic image generation.

\condensedpara{LoRA Combination for Image Customization.} Recent studies have explored combining multiple LoRA modules for multi-object synthesis~\cite{mix-of-show,cifc,lora-composer,lora_composer_tip} and content-style fusion~\cite{ziplora,multi-lora,b-lora,k-lora,cmlora,qr-lora}, demonstrating strong performance in these settings. In contrast, our work focuses on a different setting: the fusion of a spherical LoRA, which enforces strict geometric projection constraints, with a style LoRA for stylized 360-degree panoramic image generation. As a baseline, we adapt existing content-style LoRA composition methods by replacing the content LoRA with a spherical LoRA. However, this direct adaptation often fails to faithfully transfer artistic style, thereby motivating the proposed \emph{360FST} framework.

\condensedpara{Self-Attention Features of Diffusion Models.} Self-attention features extracted from diffusion models~\cite{ldm,sdxl} have been widely exploited for controllable visual generation and editing tasks~\cite{pnp,masactrl,tokenflow,infusion,tune-a-video,freecontrol,stylealigned,freepromptediting,infedit,cross-image-attention,360pant,ssaim}. These features encode rich spatial and semantic information, making them particularly effective for structure-aware and style-aware manipulation. Closely related to our work are VSP~\cite{vsp} and Style-Aligned~\cite{stylealigned}, which extract self-attention features from reference images to guide style-aligned image synthesis. Inspired by these approaches, we introduce a feature injection mechanism that transfers style-relevant self-attention features from a style branch into a spherical branch, enabling effective stylized 360-degree panoramic image generation.

\section{Methodology}
\label{sec:methodology}

\subsection{Preliminary}
\label{sec:merging_methods}

Let $W$ denote the weights of a pre-trained text-to-image (T2I) diffusion model~\cite{sdxl}. A LoRA module adapts this model to a target concept by introducing a low-rank weight update $\Delta W$. In the context of image personalization~\cite{textualinversion,dreambooth}, each LoRA is typically associated with a unique trigger word, such that its effect is activated only when this trigger word appears in the input text prompt. In this work, we consider two types of LoRA modules: a spherical LoRA ($\Delta{W_{S}}$), which enforces the geometric projection constraints required for equirectangular 360-degree panoramic image synthesis, and a style LoRA ($\Delta{W_{T}}$), which encodes specific artistic attributes. Our goal is to compose these two LoRAs to generate stylized 360-degree panoramic images that simultaneously preserve global geometric structure and faithfully manifest the target style.

A straightforward solution is to apply existing LoRA composition strategies, originally designed for content-style fusion in the perspective image domain, to combining $\Delta{W_{S}}$ and $\Delta{W_{T}}$. Below, we briefly review these LoRA composition strategies applicable to this setting. Note that as all LoRA modules in this study are trained following the standard paradigm~\cite{lora}, we restrict our analysis to composition techniques that are compatible with this conventional architecture. Methods requiring specialized training paradigms, such as B-LoRA~\cite{b-lora} or QR-LoRA~\cite{qr-lora}, are considered beyond the scope of this work. 

\condensedpara{LoRA Merge}~\cite{loramerging} is the most straightforward method, where the merged LoRA is a weighted average of the individual modules:
\begin{equation}
    \Delta W_{M} = \alpha_{S} \cdot \Delta{W_{S}} + \alpha_{T} \cdot \Delta{W_{T}} \ ,
    \label{eq:direct}
\end{equation}
where $\alpha_{S}$ and $\alpha_{T}$ are scalar weight coefficients.

\condensedpara{ZipLoRA}~\cite{ziplora} employs an optimization-based approach to learn the fine-grained merging weights by applying a unique weight to each element of the LoRA matrices:
\begin{equation}
    \Delta W_{M} = \beta_{S} \otimes \Delta{W_{S}} + \beta_{T} \otimes \Delta{W_{T}} \ ,
    \label{eq:ziplora}
\end{equation}
where $\beta_{S}$ and $\beta_{T}$ are weight vectors of the same dimension as the LoRA weights, and $\otimes$ denotes element-wise multiplication.

\condensedpara{LoRA Switch}~\cite{multi-lora} avoids direct parameter interference by activating a single LoRA module at each denoising step, switching between them at a fixed interval:
\begin{equation}
 \Delta W_{a}(t) =
\begin{cases}
\Delta{W_{S}}, & \text{if } \lfloor ((t-1) \ \text{mod} \ (2 \tau))/ \tau \rfloor = 0,\\
\Delta{W_{T}}, & \text{otherwise,}
\end{cases}
\end{equation}
where $t$ is the current denoising time step and $\tau$ is the switching interval.

\condensedpara{LoRA Composite}~\cite{multi-lora} integrates all LoRAs in each denoising step without merging weight matrices. Inspired by the Classifier-Free Guidance~\cite{classifier_free}, it computes the guided noise prediction for each LoRA-augmented model independently and then aggregates them. For our two LoRA modules ($\Delta{W_{S}}$ and $\Delta{W_{T}}$), the collective guidance $\tilde{\epsilon}(\mathbf{z}_t,\mathbf{c})$ is
\begin{equation}
\tilde{\epsilon}(\mathbf{z}_t, \mathbf{c}) = \frac{1}{2} \sum_{i \in \{S, T\}} \left[ (1+w)\epsilon_{\theta'_i}(\mathbf{z}_t, \mathbf{c}) - w\epsilon_{\theta'_i}(\mathbf{z}_t) \right]
\end{equation}
where $\theta^{\prime}_{i}$ represents the base model parameters augmented with the \emph{i}-th LoRA, $\mathbf{c}$ is the text condition, and $w$ is the guidance scale.

\condensedpara{K-LoRA}~\cite{k-lora} introduces a dynamic layer-wise selection mechanism. At each forward pass through a layer $l$, it determines which LoRA is more important and applies only that one. The selection is based on the sum of the top-K absolute values of the weight matrices:
\begin{equation}
 \Delta W_{a}[l] =
\begin{cases}
\Delta{W_{S}}[l], & \text{if } S_{S}[l] \ge S_{T}[l]\cdot \gamma,\\
\Delta{W_{T}}[l], & \text{otherwise,}
\end{cases}
\end{equation}
where $S_{S}[l]$ and $S_{T}[l]$ are the sums of the top-K absolute elements of $\Delta W_{S}[l]$ and $\Delta W_{T}[l]$, respectively, and $\gamma$ is an adjustment factor.

\begin{figure*}[t]
    \centering
\includegraphics[width=\linewidth]{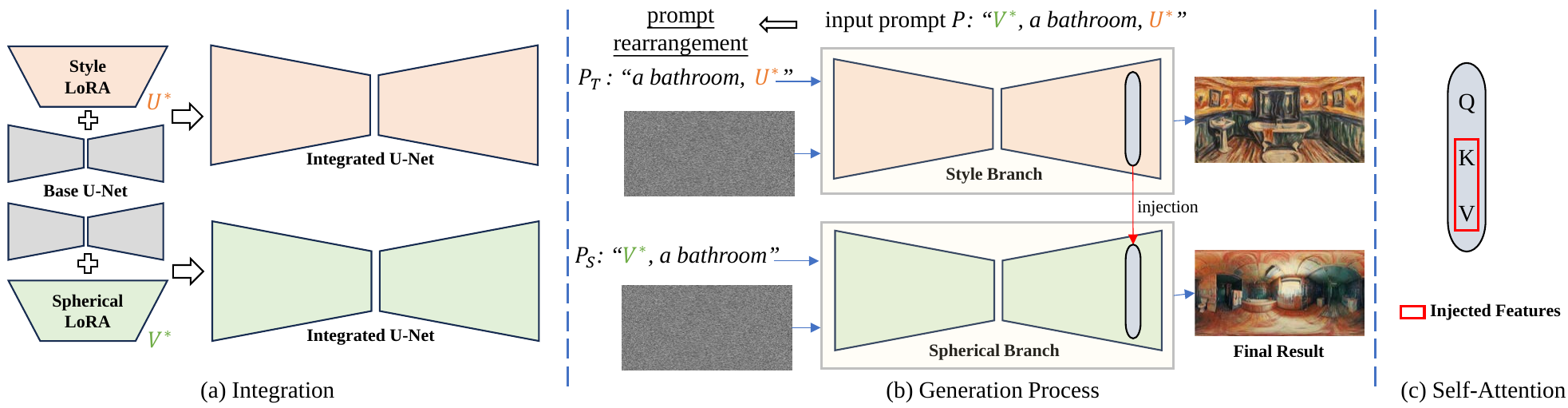}
    \caption{\textbf{The pipeline of our proposed \emph{360FST}.} (a) Construction of spherical and style branches. (b) $V^{*}$ and $U^{*}$ refer to the spherical trigger word and the style trigger word, respectively. The input prompt $P$ can be decomposed into $V^{*}$, $U^{*}$, and a base prompt describing the scene content (e.g., \emph{``a bathroom"}). (c) The key and value feature maps from self-attention layers of the style branch are injected into the spherical branch during the generation process.}
    \label{fig:framework}
\end{figure*}

\subsection{360FST for Stylized 360-Degree Panoramic Images}
\label{subsec:360fst}

Given a pre-trained T2I diffusion model, a spherical LoRA and a style LoRA, our objective is to synthesize a 360-degree panoramic image that aligns with an input text prompt $P$ containing the trigger words for both LoRAs, while faithfully reflecting the artistic attributes encoded by the style LoRA. In our experiments, we observe that although the composition methods outlined in~\cref{sec:merging_methods} are effective at preserving the global geometric structure enforced by the spherical LoRA, they often fail to synthesize images that accurately reflect the artistic characteristics of the style LoRA. This indicates that these composition strategies, originally designed for content-style fusion in the perspective image domain, are insufficient for jointly enforcing global panoramic geometry and achieving high-fidelity style transfer in the 360-degree panoramic image generation setting. 

To overcome this limitation, we propose a simple yet effective method called \emph{360FST}. Rather than resolving conflicts between geometry and style at the parameter or noise-aggregation level after they have been jointly introduced, our \emph{360FST} explicitly separates where geometric structure and stylistic appearance enter the generation process. Specifically, our approach shifts the focus from merging or selecting LoRA weight matrices to manipulating input prompts and intermediate feature representations. The overall pipeline is illustrated in~\cref{fig:framework}.

\condensedpara{Prompt Rearrangement.}
We first observe that the input prompt $P$ inherently consists of three components: a spherical trigger word $V^{*}$, a style trigger word $U^{*}$, and a base prompt describing the scene content. Instead of directly feeding $P$ into a single diffusion process, we introduce a prompt rearrangement strategy that decomposes $P$ into two distinct prompts to drive a dual-branch architecture. Specifically, we construct a spherical prompt $P_{S}$ by combining the base prompt with the spherical trigger word $V^{*}$, and a style prompt $P_{T}$ by combining the base prompt with the style trigger word $U^{*}$. These rearranged prompts are used to condition separate diffusion branches, explicitly separating the entry points of geometric structure and stylistic appearance at the input level before any feature interaction occurs.

\condensedpara{Feature Injection.}
Inspired by prior work on feature-level manipulation~\cite{pnp,freecontrol,vsp}, we design a dual-branch diffusion architecture comprising a spherical branch and a style branch. The spherical branch is formed by integrating the spherical LoRA into the pre-trained T2I model and is responsible for enforcing global panoramic geometry. The style branch integrates the style LoRA into the same backbone model and focuses on capturing artistic attributes learned from perspective images. During the denoising process, style-relevant features extracted from the style branch are injected into the spherical branch to guide style transfer without disrupting geometric consistency. Specifically, following the feature injection mechanism in~\cite{vsp}, we extract the key and value feature maps from the self-attention layers of the style branch and inject them into the corresponding self-attention layers of the spherical branch at each denoising step. By introducing style information exclusively through feature-level injection, \emph{360FST} precisely controls where stylistic appearance influences the generation process, while leaving geometry enforcement entirely to the spherical branch.

\condensedpara{Formulation of 360FST.}
At each denoising step $t$, style-rich features $\mathcal{F}_{t}$ extracted from the style branch are injected into the spherical branch. The final noise prediction $\hat{\epsilon}(\mathbf{z}_t, P_{S})$ for the spherical branch, conditioned on the spherical prompt $P_{S}$, is formulated as
\begin{equation}
\hat{\epsilon}(\mathbf{z}_t, P_{S}) = (1+w)\,\epsilon_{\theta'_{S}}(\mathbf{z}_t, P_{S}; \mathcal{F}_{t}) 
- w\,\epsilon_{\theta'_{S}}(\mathbf{z}_t; \mathcal{F}_{t}) \ ,
\label{eq:360fst}
\end{equation}
where $\theta'_{S}$ denotes the parameters of the T2I model integrated with the spherical LoRA, and $w$ is the guidance scale.

\section{Experiments}
\label{sec:experiments}

\subsection{Implementation Details}
\label{sec:implementation}

\condensedpara{LoRA Training Protocols.} All LoRA modules were trained using the DreamBooth~\cite{dreambooth} algorithm built upon the pre-trained SDXL v1.0 base model~\cite{sdxl}. We adopted the standard LoRA formulation~\cite{lora} with a rank of 4 for all LoRA modules unless otherwise specified. During training, LoRA parameters were optimized using the Adam optimizer~\cite{adam} with a batch size of 1 and a learning rate of $5\times10^{-5}$.

\condensedpara{Spherical LoRA ($\Delta{W_{S}}$).} To encode geometric constraints required for equirectangular 360-degree panoramic images, we trained the spherical LoRA on the \emph{360PanoI} dataset~\cite{stitchdiffusion}, which consists of 120 real-world 360-degree panoramic image-text pairs. The trigger word $V^{*}$ was defined as \emph{``360-degree panoramic image''}. This spherical LoRA was trained for 2000 optimization steps and fixed as the geometric baseline for all comparative methods.

\condensedpara{Style LoRA ($\Delta{W_{T}}$).} To model artistic attributes, we trained multiple style LoRAs using distinct style images either collected from~\cite{vsp} or synthesized using SDXL~\cite{sdxl}. For all style LoRAs, the trigger word $U^{*}$ was set to \emph{``szn style''}. Each style LoRA underwent training for 1000 steps.

\condensedpara{ZipLoRA Adaptation.} Among the comparative methods, ZipLoRA~\cite{ziplora} requires an additional optimization stage to determine the merging weights. We adopted a community-developed implementation version of ZipLoRA\footnote{\url{https://github.com/mkshing/ziplora-pytorch}} with specific modifications. During the training phase, we replaced the content images originally used in ZipLoRA with 360-degree panoramic images. Moreover, the resolution of the style images was $1024\times512$, aligning with the dimensions of the 360-degree panoramic images.

\condensedpara{360FST Configuration.} Following the setting in~\cite{vsp}, the guidance scale $w$ in~\cref{eq:360fst} was set to 7. To ensure horizontal boundary continuity in the generated 360-degree panoramic images, we employed the circular blending strategy~\cite{diffusion360} at inference time.

\condensedpara{General Inference Settings.} The resolution of 360-degree panoramic images during training and inference was $1024\times512$. Following the setting in ZipLoRA, the $\alpha_{S}$ and $\alpha_T$ in~\cref{eq:direct} were set to 1. For other comparative methods, default parameters were maintained. The text-to-image foundation model for all LoRA composition methods in this study was the pre-trained SDXL v1.0 base model~\cite{sdxl}. All experiments were conducted on a single NVIDIA RTX A6000 GPU.

\condensedpara{Evaluation Metrics.}
\label{subsec:evaluation} We evaluate stylized 360-degree panoramic image synthesis along three complementary dimensions: \emph{style similarity}, \emph{global geometric structure preservation}, and \emph{image-text alignment}.

For \textbf{style similarity}, following~\cite{vsp,stylealigned}, we employ DINO (ViT-B/8) embeddings~\cite{dino} to measure the average cosine similarity between reference style images generated by the pre-trained T2I model integrated with the style LoRA only and the corresponding 360-degree panoramic images produced by each LoRA composition method. This metric evaluates how well the artistic attributes encoded in the style LoRA are preserved after composition.

\begin{figure*}[t]
    \centering
\includegraphics[width=\linewidth]{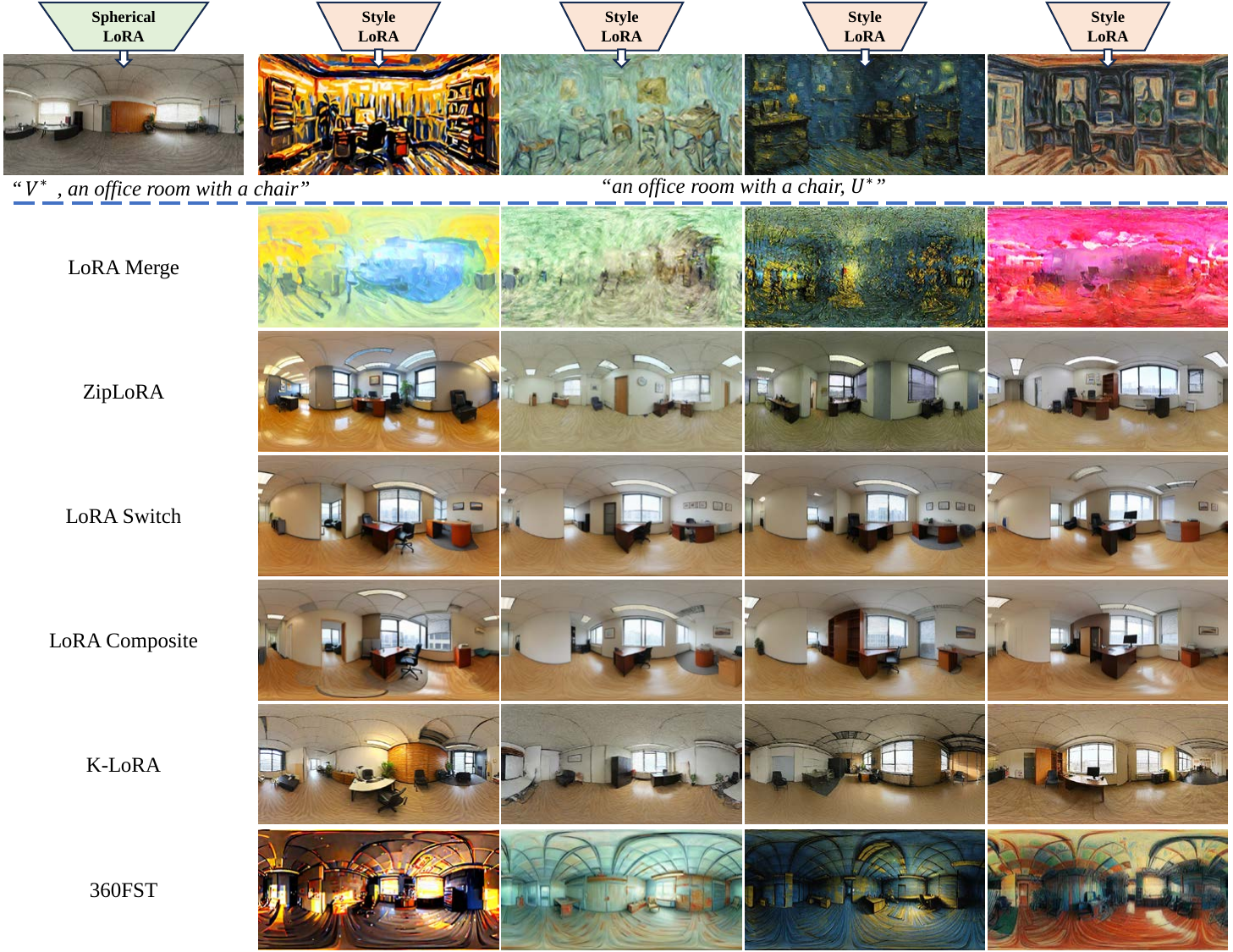}
    \caption{\textbf{Qualitative Comparison.} For all LoRA composition methods across various combinations of the spherical LoRA and four diverse style LoRAs, the input text prompt $P$ is consistently \emph{``$V^{*}$, an office room with a chair, $U^{*}$''}. Our proposed \emph{360FST} successfully synthesizes 360-degree panoramic images that well reflect the artistic attributes encoded by these style LoRAs. For more visual results, please refer to the supplementary material.}
    \label{fig:visual_com}
\end{figure*}

For \textbf{global geometric structure preservation}, OmniFID~\cite{omnifid} is commonly used to quantify geometric fidelity of generated 360-degree panoramic images. However, its calculation requires ground-truth stylized 360-degree panoramas, which are unavailable in our setting, making OmniFID inapplicable. Moreover, RGB-based metrics are sensitive to appearance changes and may conflate geometric distortions with stylistic variations, which is undesirable for evaluating geometric structure preservation under strong style transfer. To address this issue, we evaluate geometric fidelity using monocular depth maps, which provide a geometry-centric representation that is largely invariant to style-related appearance. 

Specifically, we extract monocular depth maps from generated panoramas using Depth Anywhere~\cite{depthanywhere}. Since monocular depth estimation is inherently ambiguous up to a global scale and shift, we compare depth maps using a scale-and-shift invariant RMSE (SSIRMSE)~\cite{ssirmse}, aligning each predicted depth map to a reference depth before computing the error. The reference depth is obtained from panoramas generated by the pre-trained T2I model integrated with the spherical LoRA only, serving as a consistent geometric reference. Lower SSIRMSE indicates better preservation of the global geometric structure enforced by the spherical LoRA under LoRA composition.

For \textbf{image-text alignment}, we use the CLIP score~\cite{clip,clipscore} with the ViT-L/14 backbone to measure semantic consistency between the input text prompts and the corresponding synthesized images. Since the prompts do not explicitly describe style, this metric primarily reflects content-level alignment and should be interpreted as a relative measure.

\begin{figure}[t]
    \centering
\includegraphics[width=\linewidth]{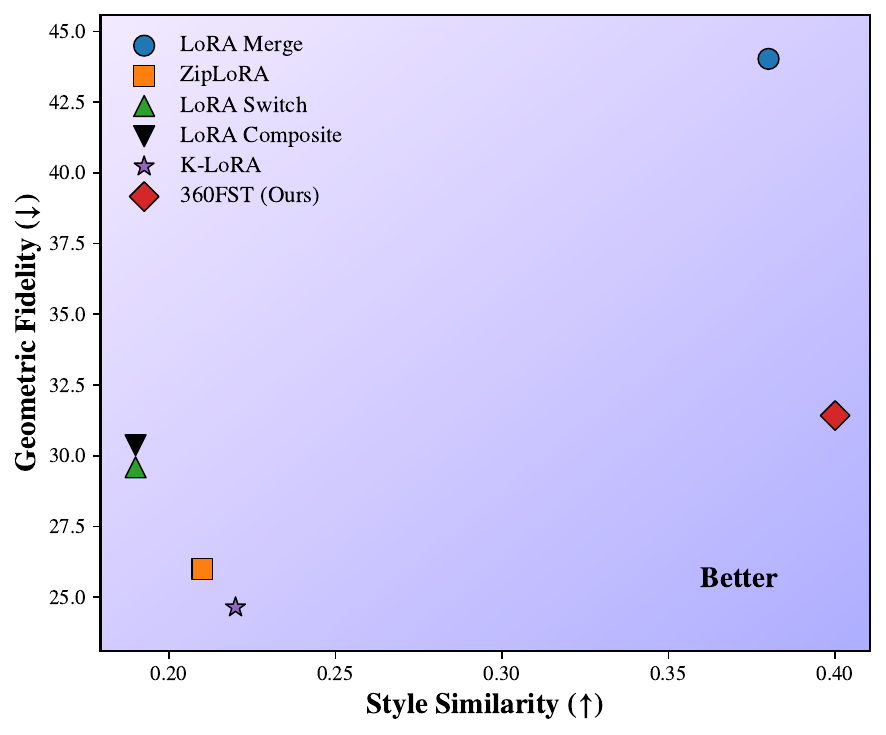}
    \caption{\textbf{Quantitative Comparison.} We compare our \emph{360FST} with other methods, using style similarity (DINO embedding similarity; higher is better) and geometric fidelity (SSIRMSE of monocular depth maps; lower is better). Bottom-right is the best.}
    \label{fig:quan_com}
\end{figure}

\subsection{Comparisons}
\label{sec:comparisons}

We evaluated the performance of \emph{360FST} against the five LoRA composition methods detailed in~\cref{sec:merging_methods} across various combinations of the spherical LoRA and multiple diverse style LoRAs. Qualitative results are presented in~\cref{fig:visual_com}. As illustrated, LoRA Merge suffers from significant content degradation and artifacts, indicating severe interference between the composed LoRA parameters. More advanced baselines, such as ZipLoRA and K-LoRA, are able to preserve the global geometric structure required for 360-degree panoramic images, but fail to adequately incorporate artistic attributes encoded in the style LoRAs. In contrast, \emph{360FST} consistently synthesizes 360-degree panoramic images that simultaneously maintain global geometric structure and faithfully manifest the target artistic styles. These qualitative results demonstrate that \emph{360FST} achieves a better balance between geometric constraints and style expressiveness than existing LoRA composition strategies.

\begin{table}[t]
    \centering
    \caption{CLIP scores of different LoRA composition methods.}
    \label{tab:clipscore}
    \footnotesize
    \setlength{\tabcolsep}{6pt}
    \begin{tabular}{cccccc}
        \toprule
        LoRA & \multirow{2}{*}{ZipLoRA} & LoRA & LoRA & \multirow{2}{*}{K-LoRA} & \multirow{2}{*}{360FST} \\
        Merge  &      & Switch     & Composite     &      &        \\
        \midrule
             22.66    &   27.79   &  27.88   &   27.89  &  27.73    &   25.74     \\
        \bottomrule
    \end{tabular}
\end{table}

To further validate these findings, we conducted a quantitative assessment along the three dimensions defined in~\cref{sec:implementation}. For each LoRA composition method, we generated a total of 1000 images (100 samples across 10 distinct style LoRAs). The trade-off between style similarity and geometric fidelity is visualized in~\cref{fig:quan_com}, while the semantic consistency, measured via CLIP scores, is presented in~\cref{tab:clipscore}. Compared to existing LoRA composition methods, \emph{360FST} achieves a better balance between geometric fidelity and style similarity, at the cost of a slight reduction in image-text alignment.

\subsection{Ablation Studies}

\begin{figure}[t]
    \centering
\includegraphics[width=0.95\linewidth]{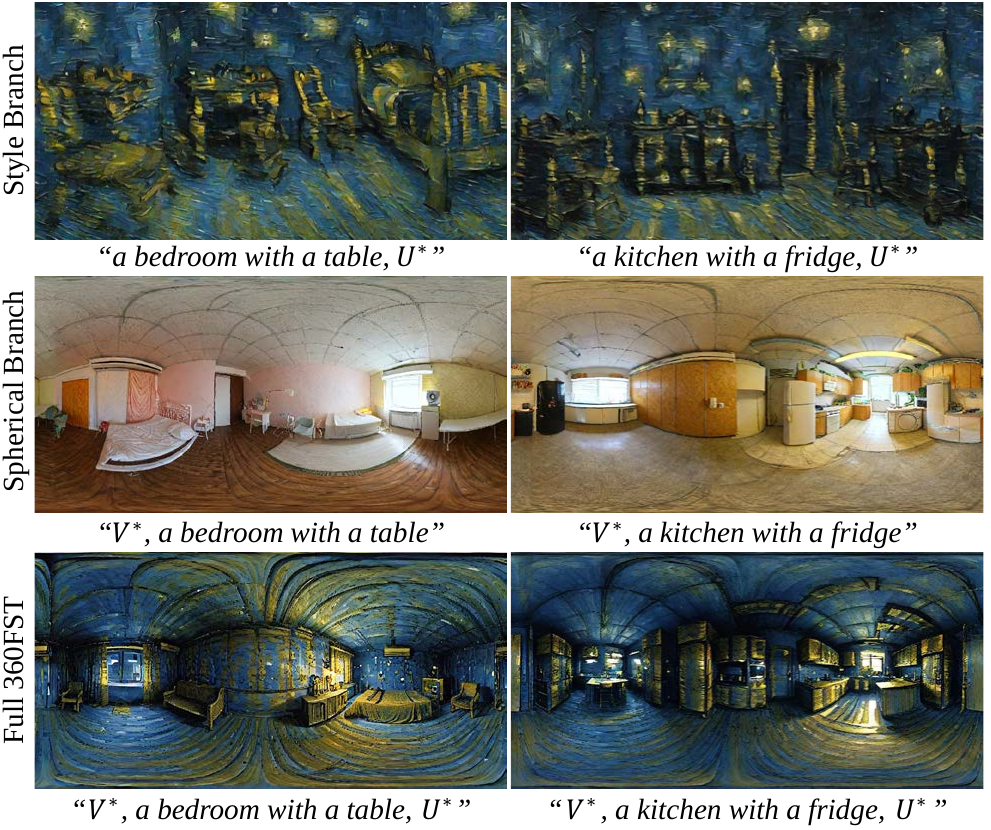}
    \caption{\textbf{Ablation study on injected features.} By injecting style-aware features into the spherical branch, \emph{360FST} successfully generates 360-degree panoramic images that manifest the stylistic attributes encoded in the style LoRA.}
    \label{fig:injected_features}
\end{figure}

\begin{figure}[t]
    \centering
\includegraphics[width=\linewidth]{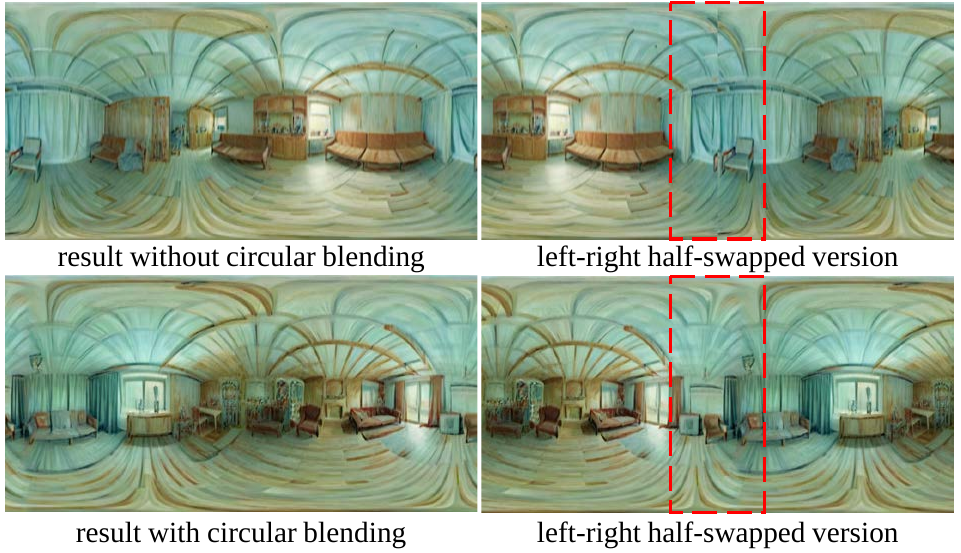}
    \caption{\textbf{Ablation study on circular blending.} The input text prompt $P$ is \emph{``$V^{*}$, a living room with a sofa, $U^{*}$"}. To facilitate visual inspection of boundary continuity, we additionally produce a left-right half-swapped version of each synthesized image by exchanging its left and right halves, and highlight the boundary area with a red dashed box.}
    \label{fig:circular_blending}
\end{figure}

\condensedpara{Injected Features.} To analyze the effect of feature injection on the final generation results, we conducted an ablation study that compares three configurations: the style branch, the spherical branch, and the full \emph{360FST}. During the denoising process, the style branch and the spherical branch independently generated images from identical initial noise maps. For comparison, \emph{360FST} synthesized 360-degree panoramic images using the same noise maps while injecting style-aware features from the style branch into the spherical branch.

The corresponding results are presented in~\cref{fig:injected_features}. We can see that the images generated by the spherical branch alone lack stylistic characteristics. In contrast, \emph{360FST} successfully integrates the injected features to produce 360-degree panoramic images that exhibit both global geometric structure and the target artistic style.

\condensedpara{Circular Blending.} To evaluate the effectiveness of circular blending in improving the horizontal boundary continuity of generated images, we conducted a controlled comparison using our proposed \emph{360FST}. Specifically, we generated 360-degree panoramic images with and without applying the circular blending strategy during the denoising process. The resulting images are presented in~\cref{fig:circular_blending}.

\begin{figure*}[hbtp]
    \centering
\includegraphics[width=\linewidth]{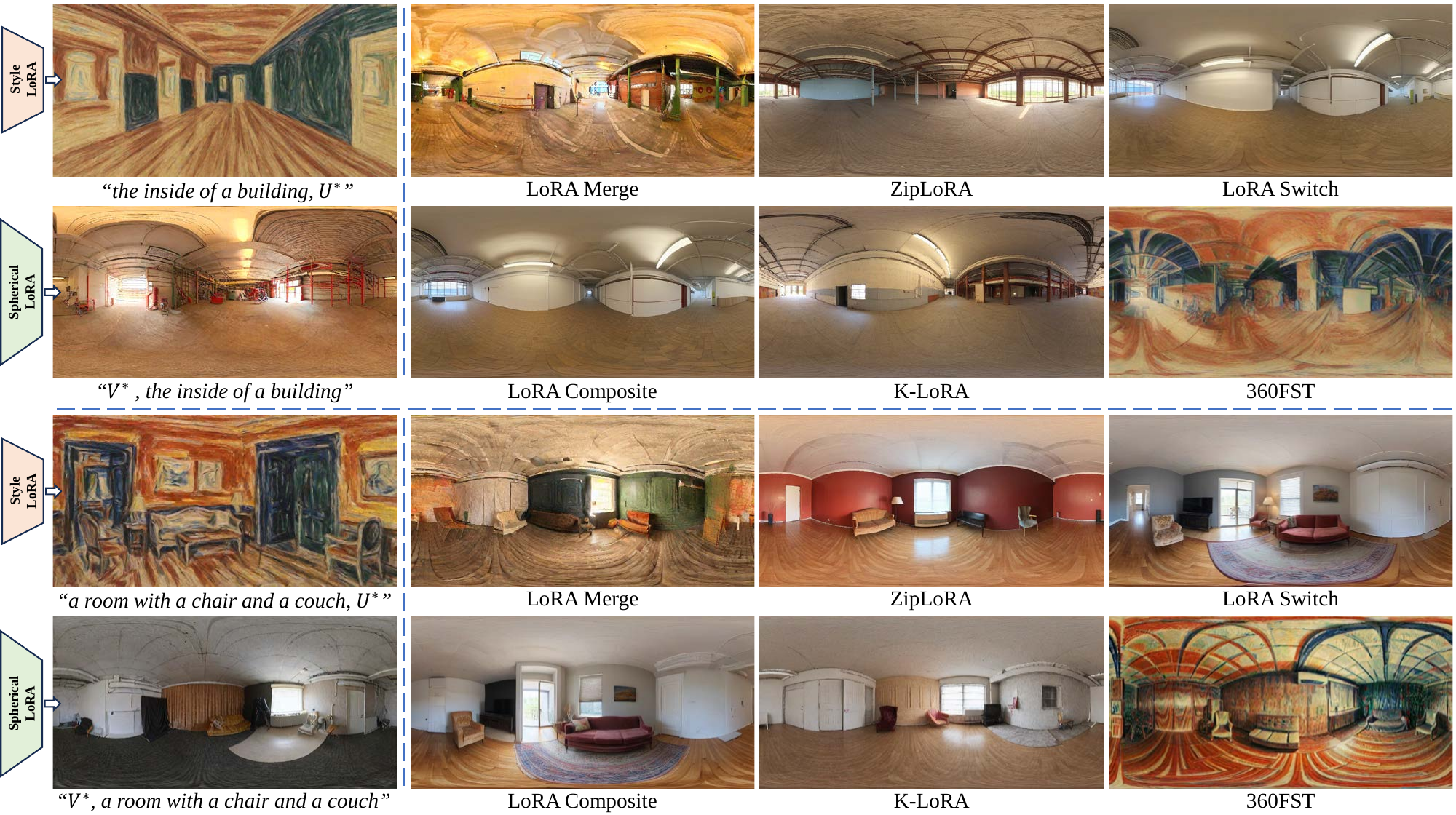}
    \caption{\textbf{Ablation study on rank of LoRA.} The first two rows show the results using the style LoRA with a rank of 8, and the input text prompt $P$ is \emph{``$V^{*}$, the inside of a building, $U^{*}$''}.  The last two rows show the results using the style LoRA with a rank of 16, and the input text prompt $P$ is \emph{``$V^{*}$, a room with a chair and a couch, $U^{*}$''}.}
    \label{fig:rank_of_lora}
\end{figure*}

\begin{figure*}[hbtp]
    \centering
\includegraphics[width=\linewidth]{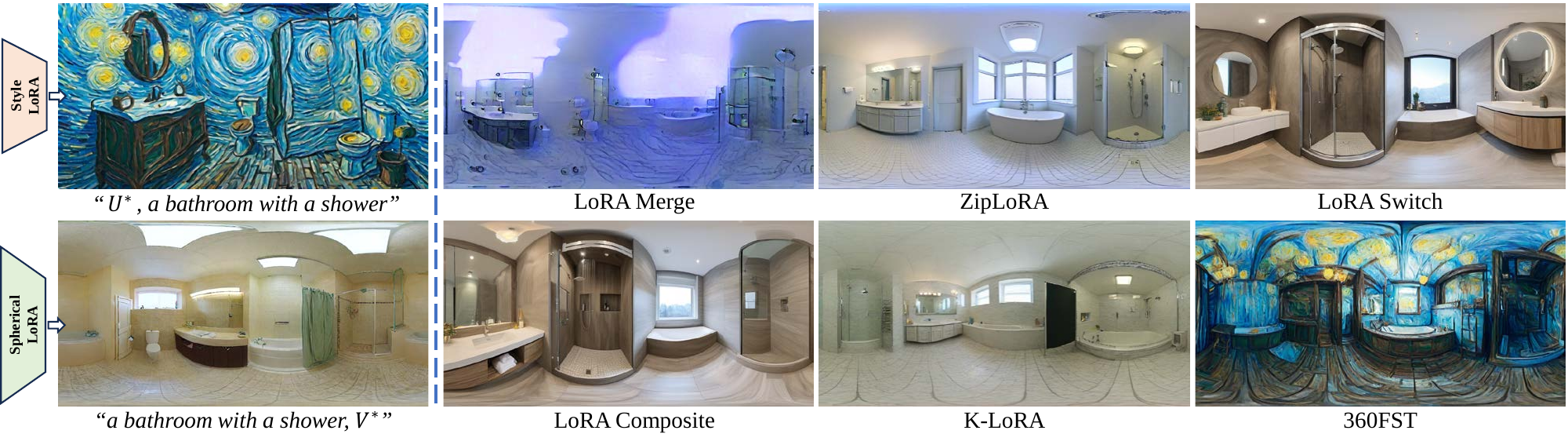}
    \caption{\textbf{Ablation study on order of trigger words.} For all LoRA composition methods, the input text prompt is \emph{``$U^{*}$, a bathroom with a shower, $V^{*}$''}. Even though the order of the two trigger words are exchanged, our proposed \emph{360FST} still generates a 360-degree panoramic image reflecting the artistic attributes encoded by the style LoRA.}
    \label{fig:order_of_trigger}
\end{figure*}

To facilitate visual assessment of boundary continuity, we additionally present a left-right half-swapped version of each generated image, obtained by exchanging the left and right halves of the panoramic image. The corresponding boundary regions are further highlighted with red dashed boxes for clarity. We can observe that the 360-degree panoramic image generated with circular blending exhibits a seamless boundary transition, whereas noticeable discontinuity remains when circular blending is not applied.

\condensedpara{Rank of LoRA.} To examine the impact of LoRA rank on the generated results, we carried out an ablation study by varying the rank of the style LoRA. Following the training protocol described in~\cref{sec:implementation}, we retrained the style LoRA with ranks of 8 and 16, respectively, while keeping all other training settings unchanged. These style LoRAs were then combined with the previously trained spherical LoRA, whose rank was fixed to 4, and applied to all LoRA composition methods. The corresponding qualitative results are shown in~\cref{fig:rank_of_lora}.

As illustrated in the figure, increasing the LoRA rank does not effectively improve the stylistic fidelity of the five comparative methods. In contrast, our proposed \emph{360FST} consistently synthesizes 360-degree panoramic images that present the target style across different style LoRA ranks, indicating that \emph{360FST} is robust to variations in LoRA capacity.

\begin{figure*}[t]
    \centering
\includegraphics[width=\linewidth]{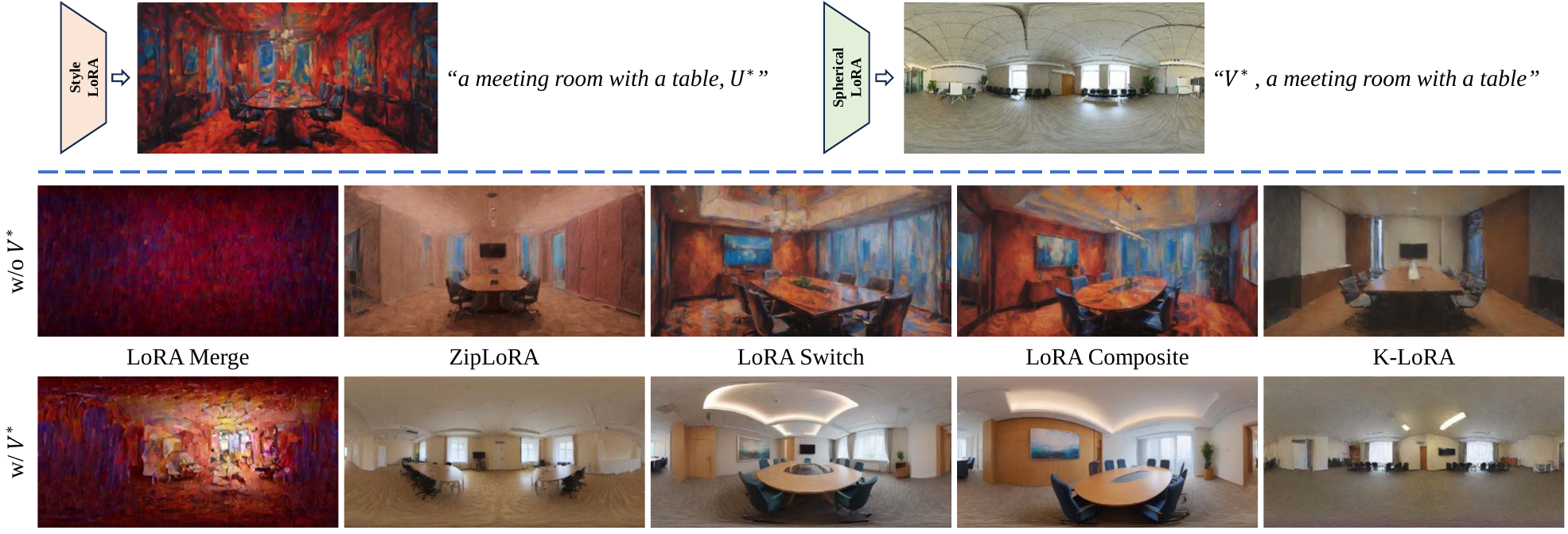}
    \caption{\textbf{Visual comparison of existing LoRA composition methods with and without the spherical trigger word $V^{*}$.} We compare the generated images when the input text prompt $P$ excludes or includes $V^{*}$. The text prompt used for all images in the second row is \emph{``$V^{*}$, a meeting room with a table, $U^{*}$''}. Here, `w/o' and `w/' refer to `without' and `with', respectively.}
    \label{fig:spherical_trigger}
\end{figure*}

\condensedpara{Order of Trigger Words.} To investigate the impact of trigger-word ordering on the generated results, we exchanged the positions of the spherical trigger word $V^{*}$ and the style trigger word $U^{*}$ within the input text prompt $P$. In this configuration, $U^{*}$ was placed at the beginning of the prompt, while $V^{*}$ was moved to the end. For \emph{360FST}, the $V^{*}$ appeared at the end of the rearranged prompt $P_{S}$, whereas the $U^{*}$ appeared at the beginning of the rearranged prompt $P_{T}$.

The qualitative results are shown in~\cref{fig:order_of_trigger}. We can observe that, despite exchanging the order of the two trigger words, LoRA Merge, ZipLoRA, LoRA Switch, LoRA Composite, and K-LoRA still fail to adequately manifest the stylistic attributes encoded in the style LoRA. Conversely, our proposed \emph{360FST} remains robust to changes in trigger-word order and consistently produces a 360-degree panoramic image that faithfully exhibits the target artistic style.

\subsection{Controlled Comparison Illustrating the Perspective-to-Panorama Mismatch}

To highlight the mismatch between perspective-trained style representations and the geometry-constrained panoramic generation domain, we conduct a controlled comparison by varying the presence of the spherical trigger word $V^{*}$ in the input prompt $P$, while keeping the base content description and the style trigger word $U^{*}$ unchanged.

As shown in~\cref{fig:spherical_trigger}, when $V^{*}$ is included, existing LoRA composition methods largely preserve the global geometric structure required for 360-degree panoramic images, but the target artistic appearance encoded by the style LoRA is not reliably expressed. This indicates that style cues learned from perspective images do not transfer straightforwardly when the generation process is constrained to satisfy panoramic projection consistency. When $V^{*}$ is removed, the outputs revert to perspective images instead of valid 360-degree panoramas. In this case, the manifested styles become closer to those encoded by the style LoRA, although they remain imperfect. Taken together, these results demonstrate that existing LoRA composition methods face a mismatch issue: the style LoRA is trained to modulate appearance in the perspective image domain, whereas the spherical LoRA shifts the generation process into a geometry-constrained panoramic domain where those style representations are not directly compatible.

\subsection{CLIP Score Degradation}

\begin{figure*}[hbtp]
    \centering
\includegraphics[width=\linewidth]{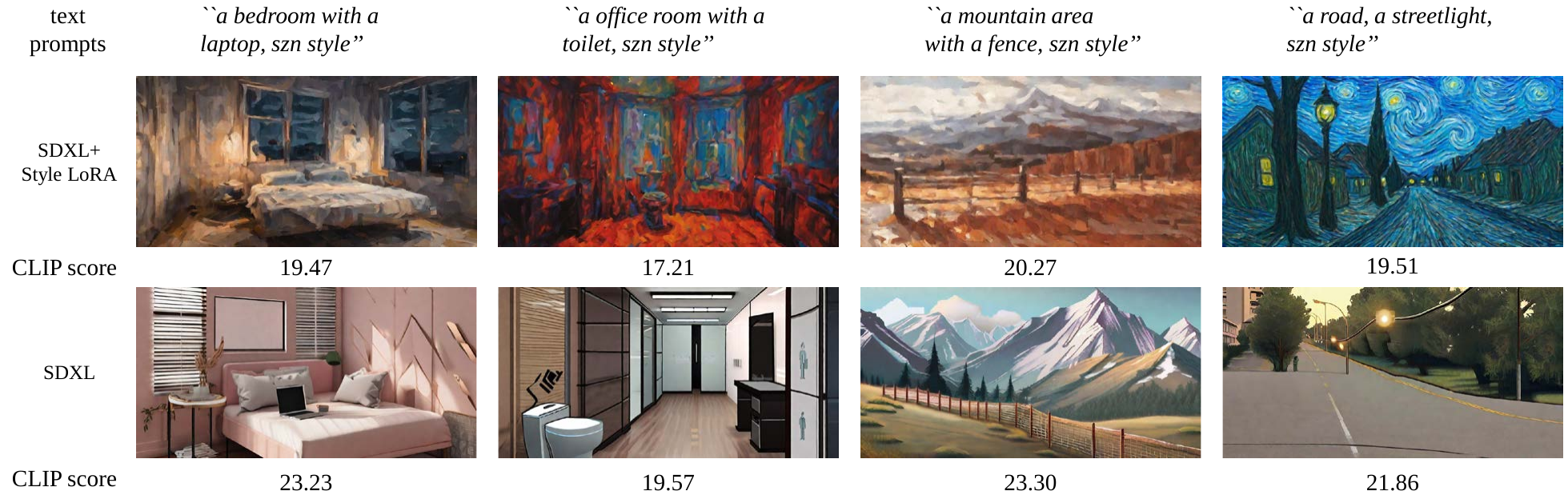}
    \caption{Examples of CLIP scores for SDXL and SDXL + Style LoRA.}
    \label{fig:clip_score}
\end{figure*}

In our experiments, the text prompts do not explicitly describe the target artistic style. Specifically, the style trigger word ``szn style'' is consistently used to represent the style. Consequently, the CLIP score in this setting mainly reflects content-level text-image alignment, rather than directly evaluating the quality of style transfer. It should therefore be interpreted as a relative measure. 

Compared with the baselines, \emph{360FST} more strongly manifests the aesthetic attributes encoded by the style LoRA. While this improves perceptual style quality, it may slightly weaken alignment with the textual content. For instance, the model may alter local appearance details or emphasize style-consistent visual patterns that are not explicitly specified in the prompt. As a result, a moderate decrease in CLIP score can occur even when the quality of style transfer improves.

To further analyze this phenomenon, we conduct a controlled experiment using 1000 prompts of the form ``content description + $U^*$'' (e.g., ``a bedroom with a laptop, szn style''). For each prompt, we generate corresponding perspective images using SDXL and SDXL integrated with a style LoRA, respectively. The resulting CLIP scores are reported in \cref{tab:clip_score_degradation}.

\begin{table}[htbp]
    \centering
    \caption{CLIP scores for different methods.}
    \label{tab:clip_score_degradation}
    \footnotesize
    \setlength{\tabcolsep}{4pt}
    \begin{tabular}{ccc}
        \toprule
        Method & SDXL & SDXL + Style LoRA \\
        \midrule
        CLIP Score & 22.06 & 18.79 \\
        \bottomrule
    \end{tabular}
\end{table}

The results suggest that stronger style injection may be accompanied by a reduction in prompt-content alignment, as measured by CLIP score, particularly in settings where the text prompts do not explicitly describe the target artistic style. This effect is consistently observed in our controlled experiments. We also provide representative examples in \cref{fig:clip_score} to qualitatively illustrate this phenomenon.

\subsection{Inference Time and VRAM Usage}

\begin{table}[t]
    \centering
    \caption{Inference efficiency at $1024{\times}512$ resolution.
    ``Comp.'' denotes LoRA Composite.}
    \label{tab:inference_time}
    \footnotesize
    \setlength{\tabcolsep}{3pt}
    \begin{tabular}{@{}lcc@{}}
        \toprule
        Method & Time (s) & VRAM (GB) \\
        \midrule
        LoRA Merge      & 4.1  & 9.4  \\
        ZipLoRA         & 5.2  & 12.6 \\
        LoRA Switch     & 9.9  & 17.5 \\
        LoRA Comp.      & 19.0 & 17.6 \\
        K-LoRA          & 12.3 & 10.6 \\
        \textbf{360FST} & 35.6 & \textbf{7.5} \\
        \bottomrule
    \end{tabular}
\end{table}

As shown in \cref{tab:inference_time}, \emph{360FST} incurs a longer inference time because it uses a dual-branch diffusion process to explicitly separate panoramic geometry and style, where this process involves the time-consuming extraction and injection of feature maps relevant to the style. This additional cost is the main computational trade-off of our method. Importantly, this overhead leads to substantially improved style fidelity while preserving panoramic geometric consistency, which is precisely the core challenge of this task.

\subsection{Other Hyperparameters for LoRA Merge and LoRA Switch}

As described in~\cref{sec:implementation} of the main paper, we adopt the default hyperparameter settings for all baseline methods in the experiments. In this section, we further evaluate the performance of selected baselines under alternative hyperparameter configurations. 

\begin{figure}[t]
    \centering
\includegraphics[width=\linewidth]{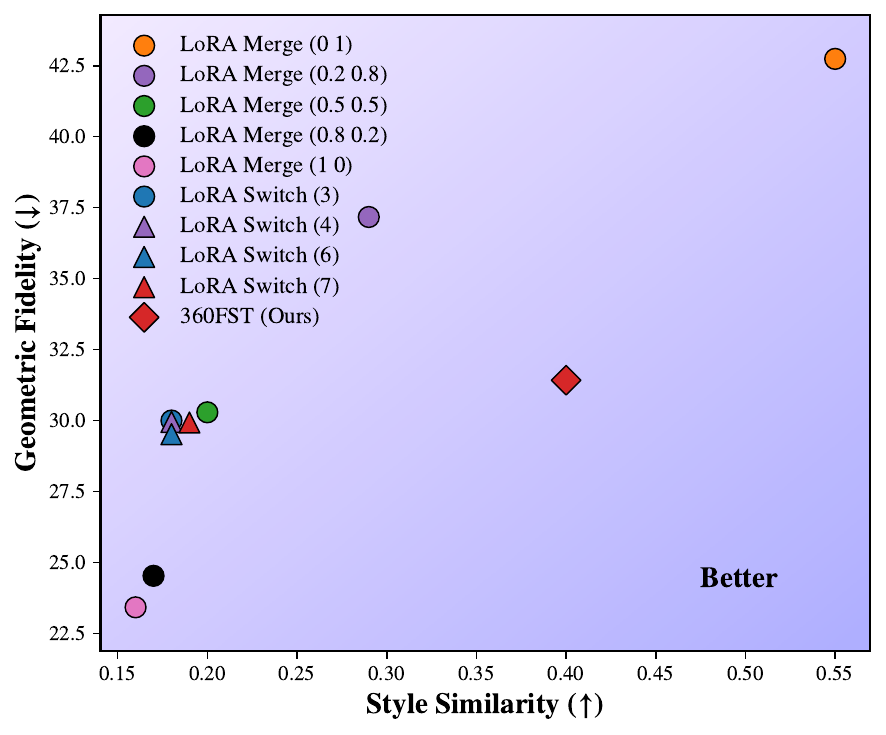}
    \caption{\textbf{Additional Quantitative Comparison.} We compare our \emph{360FST} with other methods, using style similarity (DINO embedding similarity; higher is better) and geometric fidelity (SSIRMSE of monocular depth maps; lower is better). Bottom-right is the best.}
    \label{fig:style_geometry_additional}
\end{figure}

A unified hyperparameter sweep is not directly applicable across all baselines, because their control mechanisms differ. Specifically, ZipLoRA learns merging weights through an additional optimization process, making its behavior dependent on training dynamics rather than explicitly controllable parameters. K-LoRA relies on layer-wise weight statistics of the two LoRAs, where the parameter $K$ is determined by the LoRA weight size in the official implementation\footnote{https://github.com/HVision-NKU/K-LoRA/blob/main/klora.py}, and the factor $\gamma$ is defined based on the two LoRA weights (see Eq.~(9) in~\cite{k-lora}). LoRA Composite does not expose explicit mixing coefficients, as it aggregates outputs at the inference level. Therefore, a direct hyperparameter sweep is not applicable to these methods. In contrast, LoRA Merge and LoRA Switch provide explicit and interpretable control variables, making them suitable for systematic analysis.

In the main paper, LoRA Merge is evaluated using $(\alpha_S, \alpha_T) = (1, 1)$, following the setting in ZipLoRA~\cite{ziplora}. Here, we extend this evaluation to a broader range of trade-off configurations, including $(1,0)$, $(0.8,0.2)$, $(0.5,0.5)$, $(0.2,0.8)$, and $(0,1)$. For LoRA Switch, we vary the switching interval $\tau$ from its default value of 5 to $\{3, 4, 6, 7\}$. The quantitative results under these alternative configurations are presented in~\cref{fig:style_geometry_additional}. Since higher style similarity and lower geometric distortion are both preferred, the bottom-right region is the most desirable, and our proposed \emph{360FST} lies closest to this region among the compared settings. This indicates that \emph{360FST} still achieves a better balance between geometric fidelity and style similarity.

\section{Discussion}
\label{sec:discussion}

\condensedpara{Conclusion.} In this work, we propose \emph{360FST}, a simple yet effective method for fusing spherical and style LoRAs to enable stylized 360-degree panoramic image generation through prompt rearrangement and feature injection within a dual-branch diffusion framework. By injecting style-rich features from the style branch into the spherical branch, our \emph{360FST} effectively preserves the global geometric structure while presenting the target style. Extensive experimental results demonstrate that \emph{360FST} achieves a superior balance between geometric fidelity and stylistic expressiveness compared with existing LoRA composition strategies.

\condensedpara{Limitations and Future Work.} The proposed \emph{360FST} is specifically designed for the fusion of spherical and style LoRAs. A natural extension of this work is to incorporate content LoRAs, enabling more fine-grained control over 360-degree panoramic image synthesis. Future investigations can explore pairwise fusion between spherical and content LoRAs, as well as the joint composition of spherical, content, and style LoRAs to further advance controllable 360-degree panoramic image generation.

\bibliographystyle{IEEEtran}
\bibliography{main}

@String(ICLR = {Int. Conf. Learn. Represent.})

@String(ICLR  = {ICLR})

@inproceedings{stitchdiffusion,
  title={Customizing 360-degree panoramas through text-to-image diffusion models},
  author={Wang, Hai and Xiang, Xiaoyu and Fan, Yuchen and Xue, Jing-Hao},
  booktitle={Proceedings of the IEEE/CVF Winter Conference on Applications of Computer Vision},
  pages={4933--4943},
  year={2024}
}

@article{diffpano,
  title={Diffpano: Scalable and consistent text to panorama generation with spherical epipolar-aware diffusion},
  author={Ye, Weicai and Ji, Chenhao and Chen, Zheng and Gao, Junyao and Huang, Xiaoshui and Zhang, Song-Hai and Ouyang, Wanli and He, Tong and Zhao, Cairong and Zhang, Guofeng},
  journal={Advances in Neural Information Processing Systems},
  volume={37},
  pages={1304--1332},
  year={2024}
}

@article{layerpano3d,
  title={Layerpano3d: Layered 3d panorama for hyper-immersive scene generation},
  author={Yang, Shuai and Tan, Jing and Zhang, Mengchen and Wu, Tong and Li, Yixuan and Wetzstein, Gordon and Liu, Ziwei and Lin, Dahua},
  journal={arXiv preprint arXiv:2408.13252},
  year={2024}
}

@inproceedings{k-lora,
  title={K-LoRA: Unlocking Training-Free Fusion of Any Subject and Style LoRAs},
  author={Ouyang, Ziheng and Li, Zhen and Hou, Qibin},
  booktitle={Proceedings of the Computer Vision and Pattern Recognition Conference},
  pages={13041--13050},
  year={2025}
}

@article{multi-lora,
  title={Multi-LoRA Composition for Image Generation},
  author={Zhong, Ming and Shen, Yelong and Wang, Shuohang and Lu, Yadong and Jiao, Yizhu and Ouyang, Siru and Yu, Donghan and Han, Jiawei and Chen, Weizhu},
  journal={Transactions on Machine Learning Research},
  volume={2024},
  year={2024},
  publisher={Transactions on Machine Learning Research}
}

@inproceedings{b-lora,
  title={Implicit style-content separation using b-lora},
  author={Frenkel, Yarden and Vinker, Yael and Shamir, Ariel and Cohen-Or, Daniel},
  booktitle={European Conference on Computer Vision},
  pages={181--198},
  year={2024},
  organization={Springer}
}

@inproceedings{ziplora,
  title={Ziplora: Any subject in any style by effectively merging loras},
  author={Shah, Viraj and Ruiz, Nataniel and Cole, Forrester and Lu, Erika and Lazebnik, Svetlana and Li, Yuanzhen and Jampani, Varun},
  booktitle={European Conference on Computer Vision},
  pages={422--438},
  year={2024},
  organization={Springer}
}

@article{qr-lora,
  title={QR-LoRA: Efficient and Disentangled Fine-tuning via QR Decomposition for Customized Generation},
  author={Yang, Jiahui and Ma, Yongjia and Di, Donglin and Li, Hao and Chen, Wei and Xie, Yan and Cui, Jianxun and Yang, Xun and Zuo, Wangmeng},
  journal={arXiv preprint arXiv:2507.04599},
  year={2025}
}

@article{cmlora,
  title={Cached Multi-Lora Composition for Multi-Concept Image Generation},
  author={Zou, Xiandong and Shen, Mingzhu and Bouganis, Christos-Savvas and Zhao, Yiren},
  journal={arXiv preprint arXiv:2502.04923},
  year={2025}
}

@article{lora,
  title={Lora: Low-rank adaptation of large language models.},
  author={Hu, Edward J and Shen, Yelong and Wallis, Phillip and Allen-Zhu, Zeyuan and Li, Yuanzhi and Wang, Shean and Wang, Lu and Chen, Weizhu and others},
  journal={ICLR},
  volume={1},
  number={2},
  pages={3},
  year={2022}
}

@inproceedings{ldm,
  title={High-resolution image synthesis with latent diffusion models},
  author={Rombach, Robin and Blattmann, Andreas and Lorenz, Dominik and Esser, Patrick and Ommer, Bj{\"o}rn},
  booktitle={Proceedings of the IEEE/CVF conference on computer vision and pattern recognition},
  pages={10684--10695},
  year={2022}
}

@article{mix-of-show,
  title={Mix-of-show: Decentralized low-rank adaptation for multi-concept customization of diffusion models},
  author={Gu, Yuchao and Wang, Xintao and Wu, Jay Zhangjie and Shi, Yujun and Chen, Yunpeng and Fan, Zihan and Xiao, Wuyou and Zhao, Rui and Chang, Shuning and Wu, Weijia and others},
  journal={Advances in Neural Information Processing Systems},
  volume={36},
  pages={15890--15902},
  year={2023}
}

@article{lora-composer,
  title={Lora-composer: Leveraging low-rank adaptation for multi-concept customization in training-free diffusion models},
  author={Yang, Yang and Wang, Wen and Peng, Liang and Song, Chaotian and Chen, Yao and Li, Hengjia and Yang, Xiaolong and Lu, Qinglin and Cai, Deng and Wu, Boxi and others},
  journal={arXiv preprint arXiv:2403.11627},
  year={2024}
}

@article{cifc,
  title={How to continually adapt text-to-image diffusion models for flexible customization?},
  author={Dong, Jiahua and Liang, Wenqi and Li, Hongliu and Zhang, Duzhen and Cao, Meng and Ding, Henghui and Khan, Salman H and Shahbaz Khan, Fahad},
  journal={Advances in Neural Information Processing Systems},
  volume={37},
  pages={130057--130083},
  year={2024}
}

@article{sdxl,
  title={Sdxl: Improving latent diffusion models for high-resolution image synthesis},
  author={Podell, Dustin and English, Zion and Lacey, Kyle and Blattmann, Andreas and Dockhorn, Tim and M{\"u}ller, Jonas and Penna, Joe and Rombach, Robin},
  journal={arXiv preprint arXiv:2307.01952},
  year={2023}
}

@inproceedings{dreambooth,
  title={Dreambooth: Fine tuning text-to-image diffusion models for subject-driven generation},
  author={Ruiz, Nataniel and Li, Yuanzhen and Jampani, Varun and Pritch, Yael and Rubinstein, Michael and Aberman, Kfir},
  booktitle={Proceedings of the IEEE/CVF conference on computer vision and pattern recognition},
  pages={22500--22510},
  year={2023}
}

@misc{loramerging,
  author       = {Simo Ryu},
  title        = {Merging loras},
  howpublished = {\url{https://github.com/cloneofsimo/lora}},
  year         = {2023}
}

@misc{flux,
    author={Black Forest Labs},
    title={FLUX},
    year={2024},
    howpublished={\url{https://github.com/black-forest-labs/flux}},
}

@article{classifier_free,
  title={Classifier-free diffusion guidance},
  author={Ho, Jonathan and Salimans, Tim},
  journal={arXiv preprint arXiv:2207.12598},
  year={2022}
}

@inproceedings{freecontrol,
  title={Freecontrol: Training-free spatial control of any text-to-image diffusion model with any condition},
  author={Mo, Sicheng and Mu, Fangzhou and Lin, Kuan Heng and Liu, Yanli and Guan, Bochen and Li, Yin and Zhou, Bolei},
  booktitle={Proceedings of the IEEE/CVF Conference on Computer Vision and Pattern Recognition},
  pages={7465--7475},
  year={2024}
}

@article{vsp,
  title={Visual style prompting with swapping self-attention},
  author={Jeong, Jaeseok and Kim, Junho and Choi, Yunjey and Lee, Gayoung and Uh, Youngjung},
  journal={arXiv preprint arXiv:2402.12974},
  year={2024}
}

@article{textualinversion,
  title={An image is worth one word: Personalizing text-to-image generation using textual inversion},
  author={Gal, Rinon and Alaluf, Yuval and Atzmon, Yuval and Patashnik, Or and Bermano, Amit H and Chechik, Gal and Cohen-Or, Daniel},
  journal={arXiv preprint arXiv:2208.01618},
  year={2022}
}

@inproceedings{panfusion,
  title={Taming stable diffusion for text to 360 panorama image generation},
  author={Zhang, Cheng and Wu, Qianyi and Gambardella, Camilo Cruz and Huang, Xiaoshui and Phung, Dinh and Ouyang, Wanli and Cai, Jianfei},
  booktitle={Proceedings of the IEEE/CVF Conference on Computer Vision and Pattern Recognition},
  pages={6347--6357},
  year={2024}
}

@inproceedings{unipano,
  title={What Makes for Text to 360-degree Panorama Generation with Stable Diffusion?},
  author={Ni, Jinhong and Zhang, Chang-Bin and Zhang, Qiang and Zhang, Jing},
  booktitle={Proceedings of the IEEE/CVF International Conference on Computer Vision},
  pages={16555--16564},
  year={2025}
}

@article{spherediff,
  title={SphereDiff: Tuning-free Omnidirectional Panoramic Image and Video Generation via Spherical Latent Representation},
  author={Park, Minho and Kang, Taewoong and Yun, Jooyeol and Hwang, Sungwon and Choo, Jaegul},
  journal={arXiv preprint arXiv:2504.14396},
  year={2025}
}

@article{diffusion360,
  title={Diffusion360: Seamless 360 degree panoramic image generation based on diffusion models},
  author={Feng, Mengyang and Liu, Jinlin and Cui, Miaomiao and Xie, Xuansong},
  journal={arXiv preprint arXiv:2311.13141},
  year={2023}
}

@article{par,
  title={Conditional Panoramic Image Generation via Masked Autoregressive Modeling},
  author={Wang, Chaoyang and Li, Xiangtai and Qi, Lu and Lin, Xiaofan and Bai, Jinbin and Zhou, Qianyu and Tong, Yunhai},
  journal={arXiv preprint arXiv:2505.16862},
  year={2025}
}

@inproceedings{omni2,
  title={Omni2: Unifying omnidirectional image generation and editing in an omni model},
  author={Yang, Liu and Duan, Huiyu and Zhu, Yucheng and Liu, Xiaohong and Liu, Lu and Xu, Zitong and Ma, Guangji and Min, Xiongkuo and Zhai, Guangtao and Le Callet, Patrick},
  booktitle={Proceedings of the 33rd ACM International Conference on Multimedia},
  pages={10103--10112},
  year={2025}
}

@article{pano_gen_survey,
  title={A survey on text-driven 360-degree panorama generation},
  author={Wang, Hai and Xiang, Xiaoyu and Xia, Weihao and Xue, Jing-Hao},
  journal={arXiv preprint arXiv:2502.14799},
  year={2025}
}

@inproceedings{pnp,
  title={Plug-and-play diffusion features for text-driven image-to-image translation},
  author={Tumanyan, Narek and Geyer, Michal and Bagon, Shai and Dekel, Tali},
  booktitle={Proceedings of the IEEE/CVF conference on computer vision and pattern recognition},
  pages={1921--1930},
  year={2023}
}

@article{adam,
  title={Adam: A method for stochastic optimization},
  author={Kingma, Diederik P},
  journal={arXiv preprint arXiv:1412.6980},
  year={2014}
}

@inproceedings{dino,
  title={Emerging properties in self-supervised vision transformers},
  author={Caron, Mathilde and Touvron, Hugo and Misra, Ishan and J{\'e}gou, Herv{\'e} and Mairal, Julien and Bojanowski, Piotr and Joulin, Armand},
  booktitle={Proceedings of the IEEE/CVF international conference on computer vision},
  pages={9650--9660},
  year={2021}
}

@inproceedings{clip,
  title={Learning transferable visual models from natural language supervision},
  author={Radford, Alec and Kim, Jong Wook and Hallacy, Chris and Ramesh, Aditya and Goh, Gabriel and Agarwal, Sandhini and Sastry, Girish and Askell, Amanda and Mishkin, Pamela and Clark, Jack and others},
  booktitle={International conference on machine learning},
  pages={8748--8763},
  year={2021},
  organization={PmLR}
}

@inproceedings{omnifid,
  title={Geometry fidelity for spherical images},
  author={Christensen, Anders and Mojab, Nooshin and Patel, Khushman and Ahuja, Karan and Akata, Zeynep and Winther, Ole and Gonzalez-Franco, Mar and Colaco, Andrea},
  booktitle={European Conference on Computer Vision},
  pages={276--292},
  year={2024},
  organization={Springer}
}

@inproceedings{clipscore,
  title={Clipscore: A reference-free evaluation metric for image captioning},
  author={Hessel, Jack and Holtzman, Ari and Forbes, Maxwell and Le Bras, Ronan and Choi, Yejin},
  booktitle={Proceedings of the 2021 conference on empirical methods in natural language processing},
  pages={7514--7528},
  year={2021}
}

@inproceedings{masactrl,
  title={Masactrl: Tuning-free mutual self-attention control for consistent image synthesis and editing},
  author={Cao, Mingdeng and Wang, Xintao and Qi, Zhongang and Shan, Ying and Qie, Xiaohu and Zheng, Yinqiang},
  booktitle={Proceedings of the IEEE/CVF international conference on computer vision},
  pages={22560--22570},
  year={2023}
}

@inproceedings{stylealigned,
  title={Style aligned image generation via shared attention},
  author={Hertz, Amir and Voynov, Andrey and Fruchter, Shlomi and Cohen-Or, Daniel},
  booktitle={Proceedings of the IEEE/CVF Conference on Computer Vision and Pattern Recognition},
  pages={4775--4785},
  year={2024}
}

@inproceedings{ssaim,
  title={SSAIM: Not All Self-Attentions Contain Effective Spatial Structure in Diffusion Models for Text-to-Image Editing},
  author={Yu, Zhenbo and Dai, Jimin and Zhang, Yingzhen and Yang, Jian and Luo, Lei},
  booktitle={Proceedings of the 33rd ACM International Conference on Multimedia},
  pages={9472--9480},
  year={2025}
}

@inproceedings{freepromptediting,
  title={Towards understanding cross and self-attention in stable diffusion for text-guided image editing},
  author={Liu, Bingyan and Wang, Chengyu and Cao, Tingfeng and Jia, Kui and Huang, Jun},
  booktitle={Proceedings of the IEEE/CVF conference on computer vision and pattern recognition},
  pages={7817--7826},
  year={2024}
}

@inproceedings{infedit,
  title={Inversion-free image editing with language-guided diffusion models},
  author={Xu, Sihan and Huang, Yidong and Pan, Jiayi and Ma, Ziqiao and Chai, Joyce},
  booktitle={Proceedings of the IEEE/CVF Conference on Computer Vision and Pattern Recognition},
  pages={9452--9461},
  year={2024}
}

@inproceedings{cross-image-attention,
  title={Cross-image attention for zero-shot appearance transfer},
  author={Alaluf, Yuval and Garibi, Daniel and Patashnik, Or and Averbuch-Elor, Hadar and Cohen-Or, Daniel},
  booktitle={ACM SIGGRAPH 2024 conference papers},
  pages={1--12},
  year={2024}
}

@inproceedings{tune-a-video,
  title={Tune-a-video: One-shot tuning of image diffusion models for text-to-video generation},
  author={Wu, Jay Zhangjie and Ge, Yixiao and Wang, Xintao and Lei, Stan Weixian and Gu, Yuchao and Shi, Yufei and Hsu, Wynne and Shan, Ying and Qie, Xiaohu and Shou, Mike Zheng},
  booktitle={Proceedings of the IEEE/CVF international conference on computer vision},
  pages={7623--7633},
  year={2023}
}

@article{tokenflow,
  title={Tokenflow: Consistent diffusion features for consistent video editing},
  author={Geyer, Michal and Bar-Tal, Omer and Bagon, Shai and Dekel, Tali},
  journal={arXiv preprint arXiv:2307.10373},
  year={2023}
}

@inproceedings{infusion,
  title={Infusion: Inject and attention fusion for multi concept zero-shot text-based video editing},
  author={Khandelwal, Anant},
  booktitle={Proceedings of the IEEE/CVF International Conference on Computer Vision},
  pages={3017--3026},
  year={2023}
}

@inproceedings{lora_dynamic,
  title={Dynamic adaptation of lora fine-tuning for efficient and task-specific optimization of large language models},
  author={Liao, Xiaoxuan and Wang, Chihang and Zhou, Shicheng and Hu, Jiacheng and Zheng, Hongye and Gao, Jia},
  booktitle={Proceedings of the 2025 International Conference on Artificial Intelligence and Computational Intelligence},
  pages={120--125},
  year={2025}
}

@article{lora_review,
  title={Low-rank adaptation for foundation models: A comprehensive review},
  author={Yang, Menglin and Chen, Jialin and Tao, Jinkai and Zhang, Yifei and Liu, Jiahong and Zhang, Jiasheng and Ma, Qiyao and Verma, Harshit and Zhang, Regina and Zhou, Min and others},
  journal={arXiv preprint arXiv:2501.00365},
  year={2024}
}

@inproceedings{spotdiffusion,
  title={Spotdiffusion: A fast approach for seamless panorama generation over time},
  author={Frolov, Stanislav and Moser, Brian B and Dengel, Andreas},
  booktitle={2025 IEEE/CVF Winter Conference on Applications of Computer Vision (WACV)},
  pages={2073--2081},
  year={2025},
  organization={IEEE}
}

@article{depthanywhere,
  title={Depth anywhere: Enhancing 360 monocular depth estimation via perspective distillation and unlabeled data augmentation},
  author={Wang, Ning-Hsu Albert and Liu, Yu-Lun},
  journal={Advances in Neural Information Processing Systems},
  volume={37},
  pages={127739--127764},
  year={2024}
}

@article{ssirmse,
  title={Towards robust monocular depth estimation: Mixing datasets for zero-shot cross-dataset transfer},
  author={Ranftl, Ren{\'e} and Lasinger, Katrin and Hafner, David and Schindler, Konrad and Koltun, Vladlen},
  journal={IEEE transactions on pattern analysis and machine intelligence},
  volume={44},
  number={3},
  pages={1623--1637},
  year={2020},
  publisher={IEEE}
}

@inproceedings{360pant,
  title={360PanT: Training-Free Text-Driven 360-Degree Panorama-to-Panorama Translation},
  author={Wang, Hai and Xue, Jing-Hao},
  booktitle={2025 IEEE/CVF Winter Conference on Applications of Computer Vision (WACV)},
  pages={212--221},
  year={2025},
  organization={IEEE}
}

@article{lora_composer_tip,
  title={Lora-composer: Leveraging low-rank adaptation for multi-concept customization in training-free diffusion models},
  author={Yang, Yang and Wang, Wen and Peng, Liang and Song, Chaotian and Chen, Yao and Li, Hengjia and Yang, Xiaolong and Lu, Qinglin and Cai, Deng and He, Xiaofei and others},
  journal={IEEE Transactions on Image Processing},
  volume={34},
  pages={8145--8158},
  year={2025},
  publisher={IEEE}
}

@article{lora_peft_tip,
  title={Mlae: Masked lora experts for parameter-efficient fine-tuning},
  author={Wang, Junjie and Yang, Guangjing and Chen, Wentao and Yi, Huahui and Wu, Xiaohu and Lin, Zhouchen and Lao, Qicheng},
  journal={IEEE Transactions on Image Processing},
  year={2026},
  publisher={IEEE}
}

\section{More Visual Results}

\begin{figure*}[hbtp]
    \centering
    \vspace{3mm}
\includegraphics[width=\linewidth]{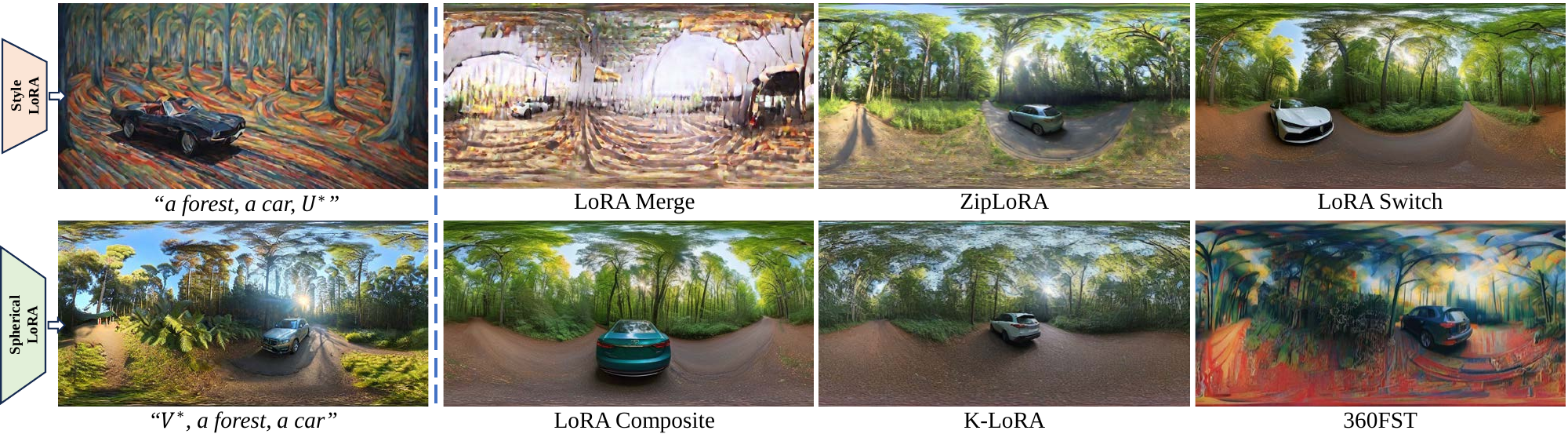}
    \caption{The input text prompt $P$ is \emph{``$V^{*}$, a forest, a car, $U^{*}$''}.}
    \label{fig:supple4}
        \vspace{3mm}
\end{figure*}

\begin{figure*}[hbtp]
    \centering
\includegraphics[width=\linewidth]{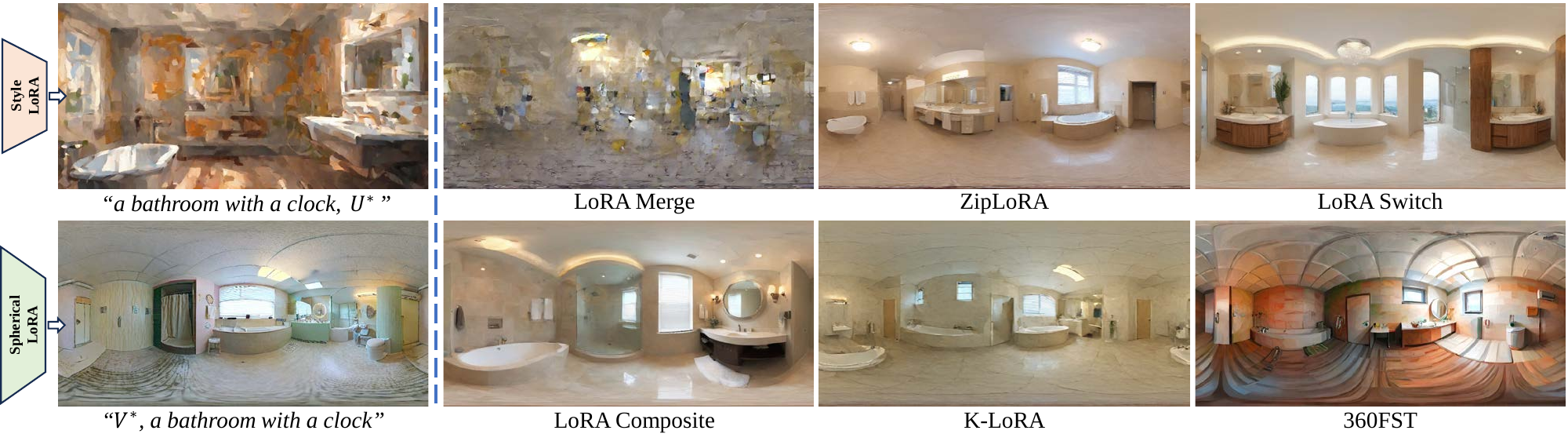}
    \caption{The input text prompt $P$ is \emph{``$V^{*}$, a bathroom with a clock, $U^{*}$''}.}
    \label{fig:supple5}
\end{figure*}

\begin{figure*}[hbtp]
    \centering
\includegraphics[width=\linewidth]{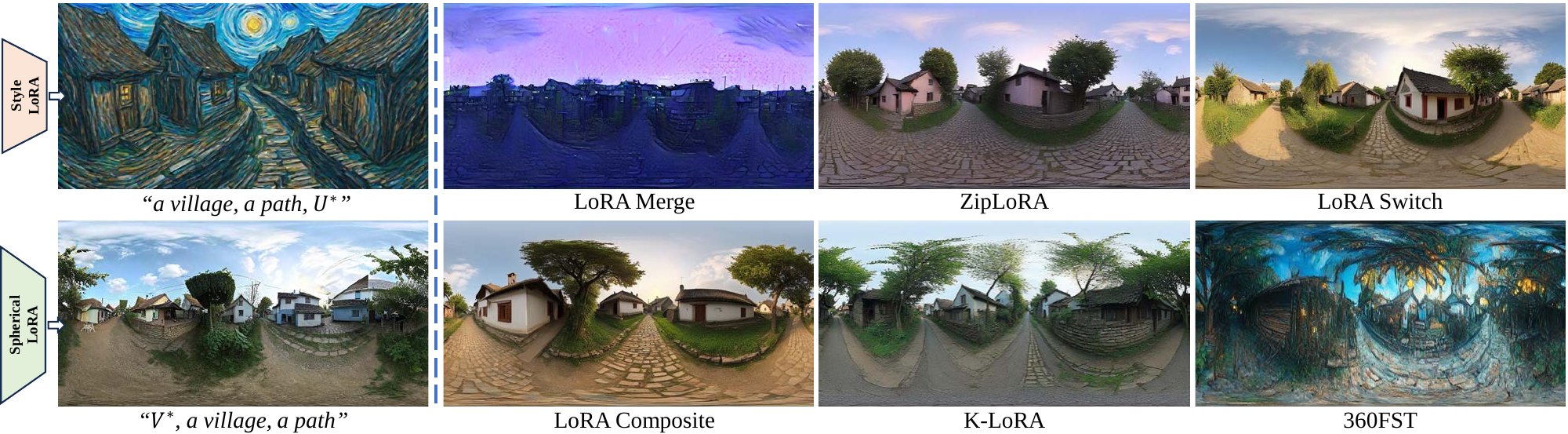}
    \caption{The input text prompt $P$ is \emph{``$V^{*}$, a village, a path, $U^{*}$''}.}
    \label{fig:supple6}
\end{figure*}

\begin{figure*}[hbtp]
    \centering
        \vspace{3mm}
\includegraphics[width=\linewidth]{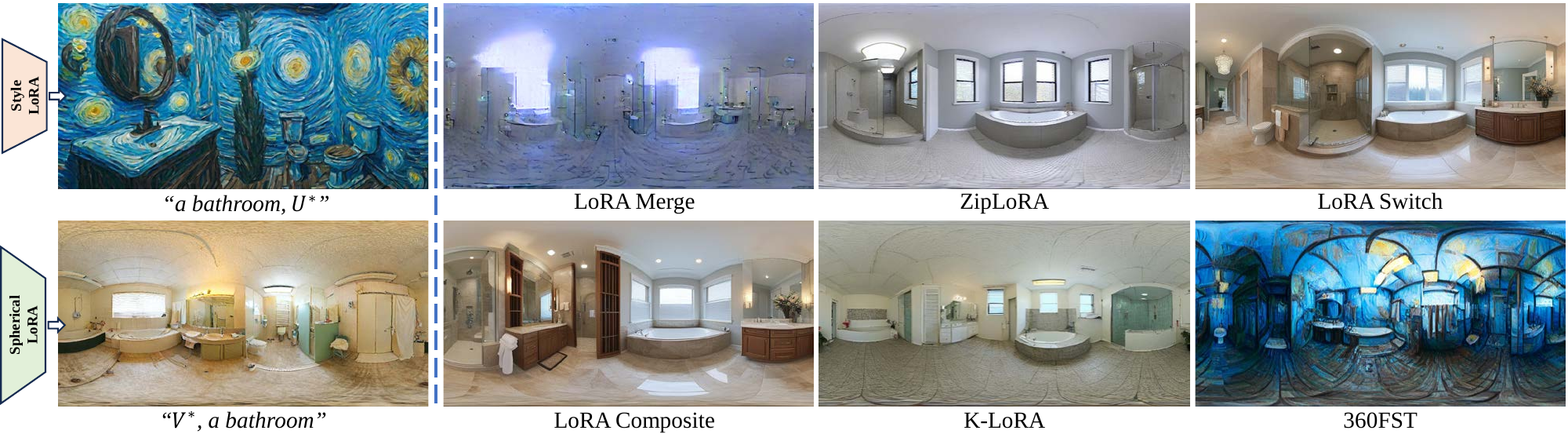}
    \caption{The input text prompt $P$ is \emph{``$V^{*}$, a bathroom, $U^{*}$''}.}
    \label{fig:supple1}
        \vspace{3mm}
\end{figure*}

\begin{figure*}[hbtp]
    \centering
\includegraphics[width=\linewidth]{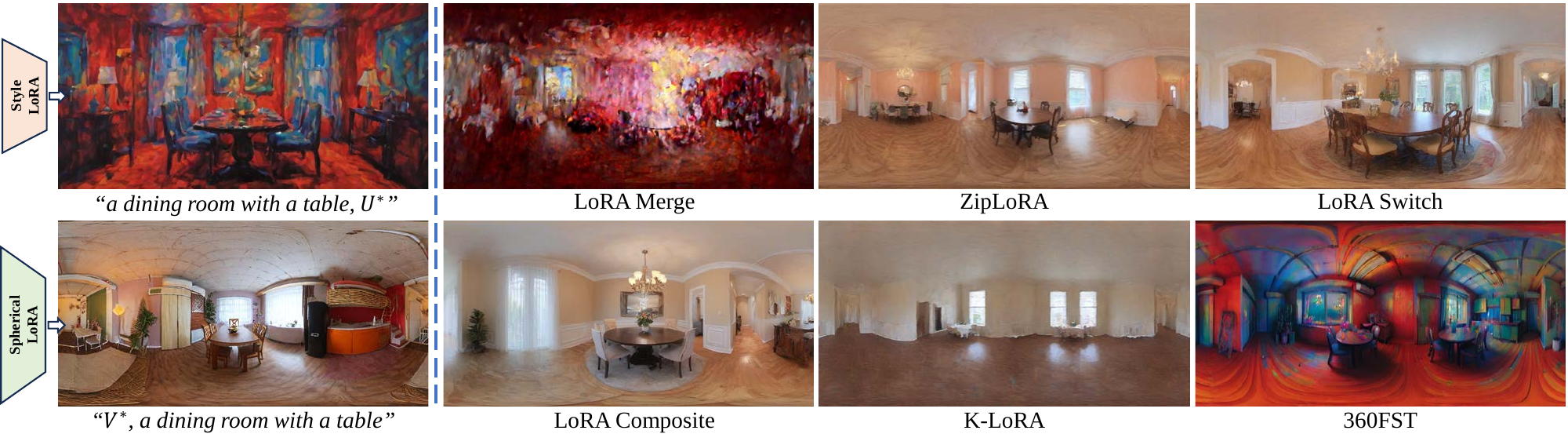}
    \caption{The input text prompt $P$ is \emph{``$V^{*}$, a dining room with a table, $U^{*}$''}.}
    \label{fig:supple2}
\end{figure*}

\begin{figure*}[hbtp]
    \centering
\includegraphics[width=\linewidth]{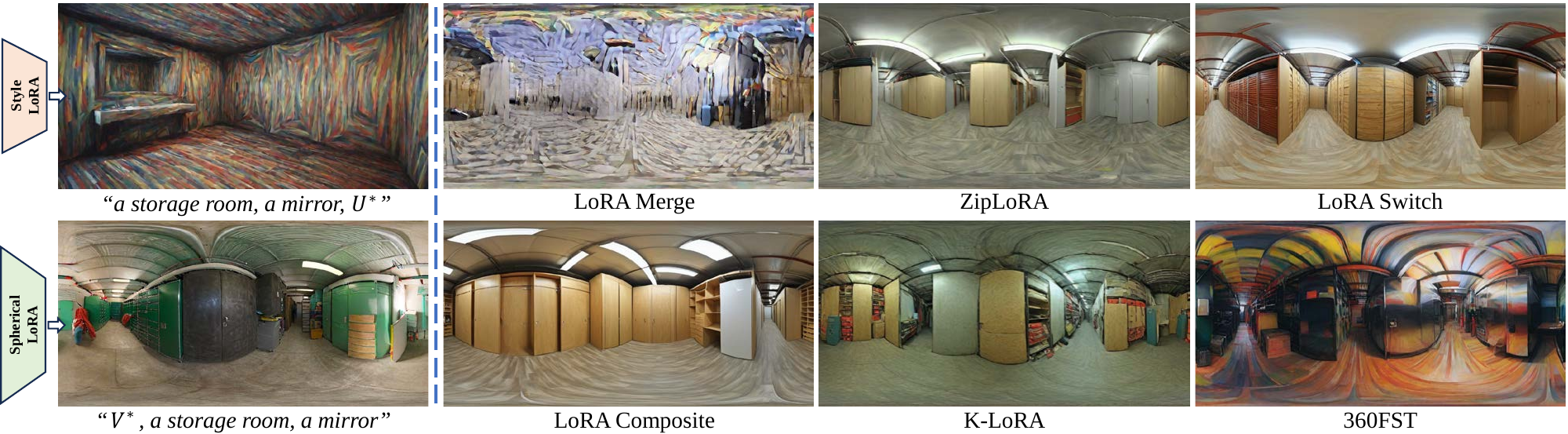}
    \caption{The input text prompt $P$ is \emph{``$V^{*}$, a storage room, a mirror, $U^{*}$''}.}
    \label{fig:supple3}
\end{figure*}

\begin{figure*}[hbtp]
    \centering
\includegraphics[width=\linewidth]{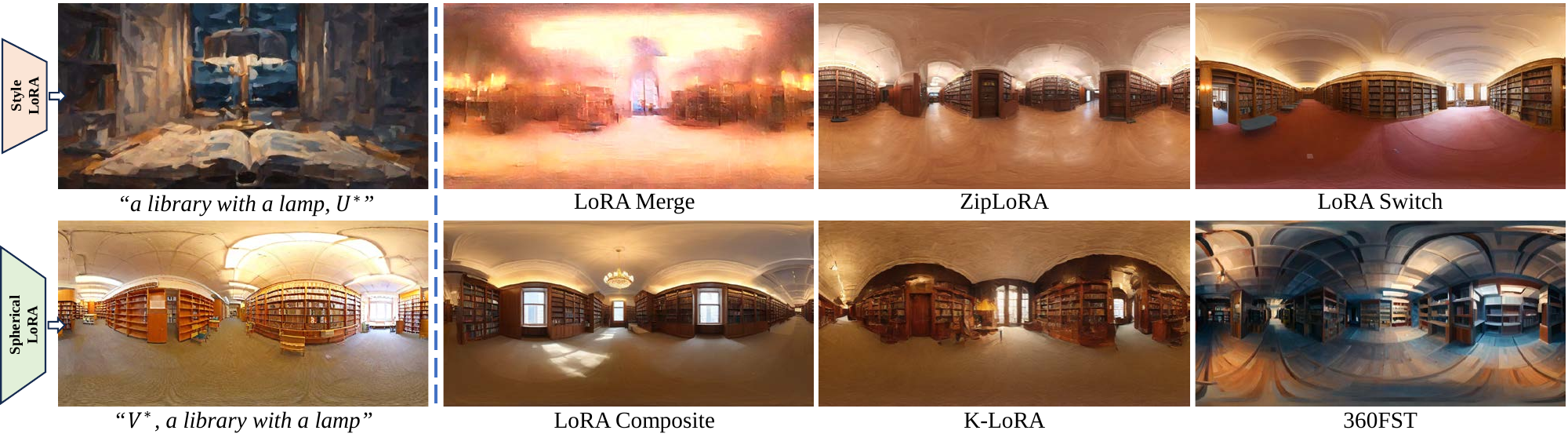}
    \caption{The input text prompt $P$ is \emph{``$V^{*}$, a library with a lamp, $U^{*}$''}.}
    \label{fig:supple7}
\end{figure*}

\begin{figure*}[hbtp]
    \centering
\includegraphics[width=\linewidth]{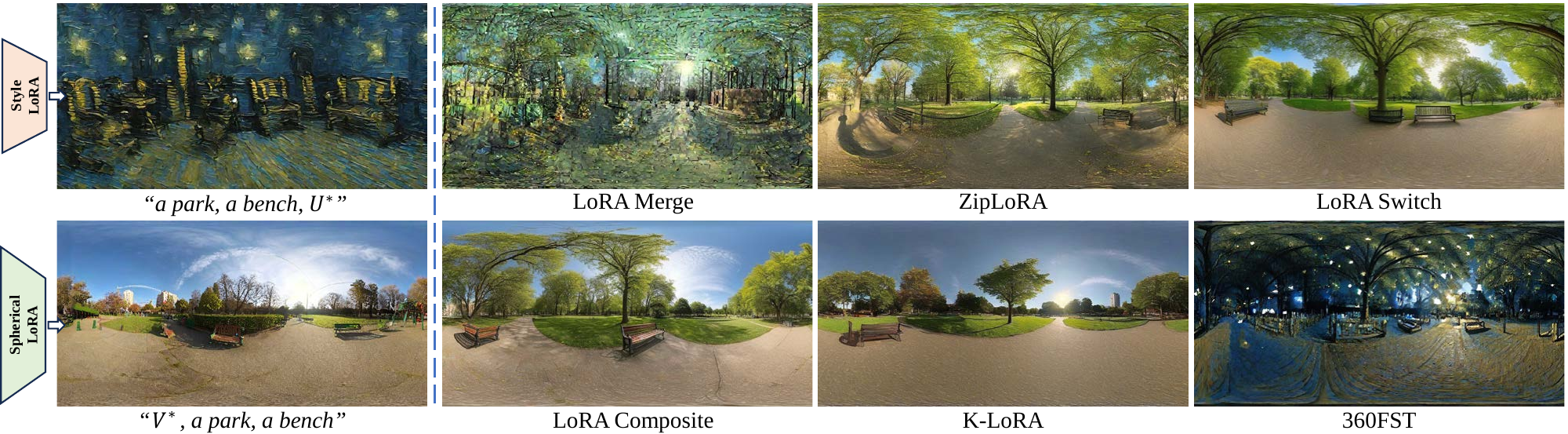}
    \caption{The input text prompt $P$ is \emph{``$V^{*}$, a park, a bench, $U^{*}$''}.}
    \label{fig:supple8}
\end{figure*}

\begin{figure*}[hbtp]
    \centering
\includegraphics[width=\linewidth]{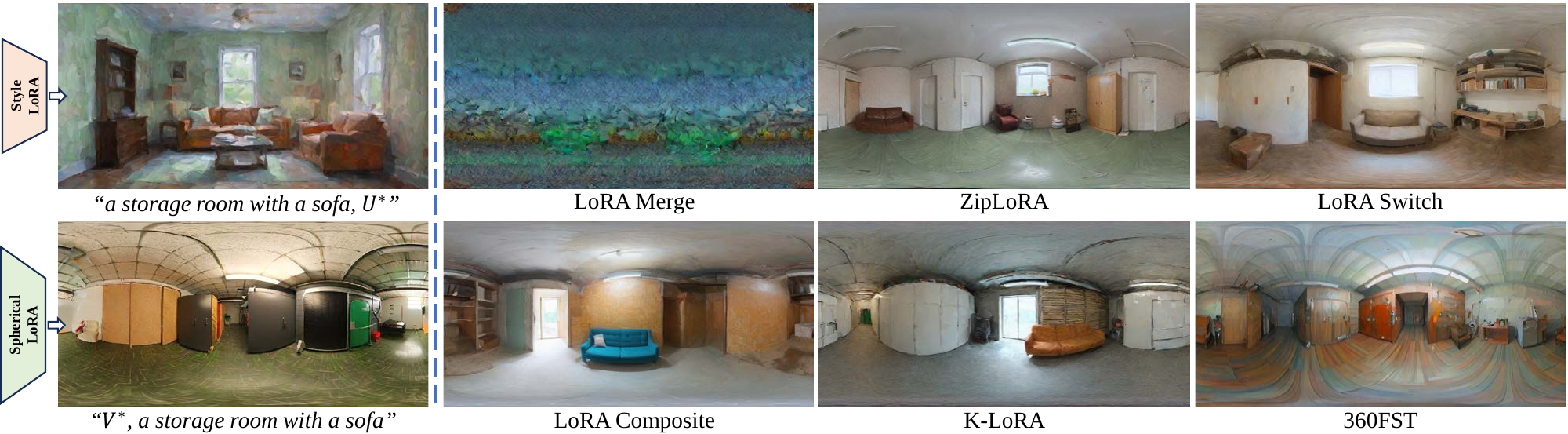}
    \caption{The input text prompt $P$ is \emph{``$V^{*}$, a storage room with a sofa, $U^{*}$''}.}
    \label{fig:supple9}
\end{figure*}

% \clearpage

% \clearpage

% \bibliographystyle{IEEEtran}
% \bibliography{main}

% \newpage

\vfill

\end{document}